\documentclass{article}
\usepackage{iclr2027_conference,times}

\usepackage{amsmath,amsfonts,bm}

\def\eqref#1{equation~\ref{#1}}

\def\1{\bm{1}}

\DeclareMathAlphabet{\mathsfit}{\encodingdefault}{\sfdefault}{m}{sl}
\SetMathAlphabet{\mathsfit}{bold}{\encodingdefault}{\sfdefault}{bx}{n}

\usepackage{hyperref}
\usepackage{url}

\usepackage{graphicx}
\usepackage{booktabs}
\usepackage{multirow}
\usepackage{wrapfig}
\usepackage{needspace}
\usepackage[capitalize,noabbrev]{cleveref}

\usepackage{xcolor}
\usepackage{listings}
\lstdefinestyle{prompt}{basicstyle=\ttfamily\footnotesize,breaklines=true,breakatwhitespace=true,breakindent=0pt,columns=fixed,showstringspaces=false,aboveskip=0pt,belowskip=0pt}
\usepackage[most]{tcolorbox}
\newtcblisting{promptbox}[1]{listing only,breakable,colback=gray!5,colframe=black!60,arc=3pt,boxrule=0.6pt,left=3pt,right=3pt,top=2pt,bottom=2pt,fonttitle=\small\bfseries,title={#1},before skip=6pt,after skip=6pt,listing options={style=prompt}}
\newcommand{\res}[2]{#1\,{\color{gray}\scriptsize$\pm$#2}}
\newcommand{\bres}[2]{\textbf{#1}\,{\color{gray}\scriptsize$\pm$#2}}
 \usepackage{enumitem}

\usepackage{microtype}
\usepackage{caption}

\let\iclrsection\section
\let\iclrsubsection\subsection
\RenewDocumentCommand{\section}{s o m}{\par\vspace{-\dimexpr 4pt+\lastskip\relax}%
  \IfBooleanTF{#1}{\iclrsection*{#3}}{\IfNoValueTF{#2}{\iclrsection{#3}}{\iclrsection[#2]{#3}}}\vspace{-7pt}}
\RenewDocumentCommand{\subsection}{s o m}{\par\vspace{-\dimexpr 3pt+\lastskip\relax}%
  \IfBooleanTF{#1}{\iclrsubsection*{#3}}{\IfNoValueTF{#2}{\iclrsubsection{#3}}{\iclrsubsection[#2]{#3}}}\vspace{-4pt}}

\title{Probabilistic Reasoning Over Visual Evidence for Compositional VQA}

\author{%
  Maxwell Nickell \quad Zhi Tu \quad Jimson Huang \quad Tianyi Zhang \\
  Purdue University\\
  West Lafayette, IN 47907, USA \\
  \texttt{\{mnickel, tu85, huan2073, tianyi\}@purdue.edu} \\
}

\iclrfinalcopy

\newcommand{\tool}{PROVE}

\begin{document}

\maketitle

\begin{abstract}
Training-free compositional methods answer visual questions by chaining pretrained vision and language models to collect intermediate evidence and compose answers. Methods that execute a program to answer a question make hard decisions on each perception, discarding its uncertainty, while methods that keep perceptions uncertain follow a fixed evidence collection strategy. We introduce {\tool} (Probabilistic Reasoning Over Visual Evidence), a training-free neuro-symbolic framework for compositional visual question answering that adaptively collects uncertain visual evidence. {\tool} preserves perception uncertainty with calibrated probabilistic logic facts that define a Bayesian network, then answers the query by exact inference with ProbLog. Under matched components on five benchmarks, {\tool} outperforms the best of six training-free compositional methods by up to $21.2$ points and improves over the non-thinking VLMs it is built on by up to $34.6$ points. A deterministic ablation that rounds each perception to true or false shows that preserving uncertainty adds up to $6.8$ points, with the gain rising to $8.3$ points on questions with the most borderline perceptions. {\tool} also inherits gains in LLM reasoning, as thinking mode alone adds up to $26.0$ points.
\end{abstract}
\section{Introduction}
\label{sec:introduction}
Compositional visual question answering~\citep{hudson2019gqa, johnson2017clevr, johnson2017inferring, suhr2019nlvr2, bogin2021covr} requires a system to understand both the visual context and the natural-language query and conduct multi-step reasoning over visual perceptions to produce an answer. Leveraging the code generation capabilities of large language models (LLMs)~\citep{Codex, Austin2021, PAL}, training-free compositional methods~\citep{Visprog, ViperGPT, RVP, HYDRA, Vieira, NePTune} have emerged as a promising direction. These methods use the LLM as a planner that writes a program calling various vision models to understand the visual context, and execute that program to answer the query. They need no task-specific training, inherit gains in foundation-model components, and expose an explicit intermediate structure rather than computing the answer in a forward pass.

Despite these advantages, answering questions that require extensive visual reasoning remains challenging for these methods~\citep{ExoVIP, ZeroShotVP}. First, LLMs still struggle with logical reasoning, especially when the reasoning requires multiple steps and needs to consider the relationships between multiple entities~\citep{SaparovHe2023, Dziri2023, Mirzadeh2025}. Second, even strong foundation models produce uncertain outputs on visually ambiguous or borderline cases, yet these methods do not effectively maintain this uncertainty while collecting evidence. Methods that resolve a query by executing a program~\citep{Visprog, ViperGPT, RVP, HYDRA} make a hard decision on the result of each perception, discarding its uncertainty, while methods that keep each perception uncertain~\citep{Vieira, NAVER, NePTune} have no such decision to act on, so they fix their evidence collection strategy in advance, missing any unanticipated evidence.

This naturally leads to a question: \emph{how can we adaptively collect evidence while considering perception uncertainty and conduct robust logical reasoning?} To this end, we introduce {\tool} (\textbf{P}robabilistic \textbf{R}easoning \textbf{O}ver \textbf{V}isual \textbf{E}vidence), a training-free neuro-symbolic framework for compositional VQA that adaptively collects visual evidence, represents its uncertainty as calibrated probabilities, and conducts probabilistic logical reasoning to answer the query.

Given a query and one or more images, {\tool} introduces an adaptive evidence collection module, in which a coordinator LLM requests detections, verifications, and scene context step by step until sufficient evidence has been collected, representing each image as a set of probabilistic logic facts (entities, attributes, relationships) that define a Bayesian network. {\tool} avoids making a hard decision on a perception while collecting evidence and does not fix its evidence collection strategy, as the coordinator is guided only by the query and its history of actions. {\tool} then converts the query into a symbolic logic rule over the collected evidence and computes the probability of each hypothesis, returning the most probable one as the answer. By delegating that inference to a symbolic reasoning engine rather than the LLM, {\tool} resolves uncertainty only at inference, keeping the logical reasoning robust and carrying the uncertainty of every perception through to the answer.

To evaluate {\tool}, we compare it with six training-free compositional methods~\citep{Visprog, ViperGPT, RVP, HYDRA, Vieira, NePTune} on five compositional VQA benchmarks, with every method using the same detector, vision-language model (VLM), and LLM (\cref{sec:results}). {\tool} achieves the highest accuracy on all five, improving over the best compositional method by $21.2$ points on CLEVR (NePTune), $9.6$ on CLEVR-Humans (RVP), $8.6$ on COVR (RVP), $7.0$ on GQA (ViperGPT), and $5.6$ on NLVR2 (RVP). To isolate the effect of preserving uncertainty, we construct DePROVE, a deterministic ablation that rounds each calibrated perception to true or false and reasons with boolean logic (\cref{sec:uncertainty}). {\tool} gains $6.8$ points on GQA and COVR, $2.8$ on CLEVR-Humans, and $2.6$ on CLEVR over DePROVE. Preserving uncertainty matters most where perceptions are borderline, with the gain rising to $8.3$ points when the least certain perception lies within $0.1$ of the decision threshold and falling to $1.8$ when every perception is at least $0.3$ away. {\tool} also outperforms the non-thinking VLMs it is built on, by up to $34.6$ points over BLIP-2 on CLEVR-Humans. Finally, {\tool} improves with stronger LLM reasoning, and thinking mode alone adds up to $26.0$ points (\cref{sec:components}).

\begin{figure}[t]
  \centering
  \includegraphics[width=1\textwidth, trim=0 10bp 0 11bp, clip]{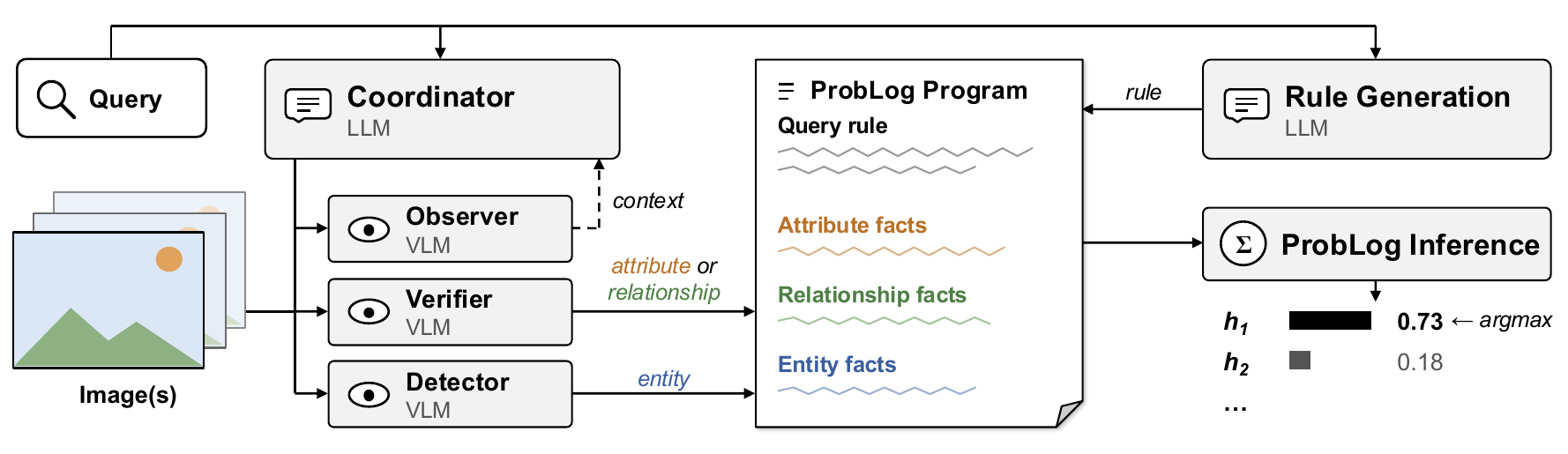}
    \caption{Overview of {\tool}. An LLM coordinator collects the evidence a query needs through atomic calls to a detector and VLM. Detections and verifications enter a ProbLog program as probabilistic entity, attribute, and relationship facts, while the observer returns visual context only to the coordinator. A rule-generation LLM writes the query rule over these facts, and ProbLog infers each hypothesis's probability exactly. The most probable hypothesis is returned with its probability.}
  \label{fig:pipeline}
\end{figure}

Overall, this work makes the following contributions:
\begin{enumerate}
[label=\textbf{C\arabic*}, leftmargin=*, itemsep=0pt, topsep=-\parskip, parsep=0pt]
    \item We introduce \tool{}, a training-free neuro-symbolic framework for compositional VQA that represents adaptively collected visual evidence as calibrated probabilistic facts in a Bayesian network and answers by exact inference with ProbLog.
    \item We propose an adaptive evidence collection module guided by the query and history of actions, which collects evidence without making a hard decision on any perception and without a fixed evidence collection strategy.
    \item We show that, under matched components, {\tool} outperforms six training-free compositional methods on five benchmarks, gains most from preserving uncertainty on borderline perceptions, outperforms the non-thinking VLMs it is built on, and improves with the LLM's reasoning.
\end{enumerate}

\section{Related Work}
\paragraph{Compositional VQA.}
Compositional VQA~\citep{hudson2019gqa, johnson2017clevr, johnson2017inferring, suhr2019nlvr2, bogin2021covr} requires multi-step reasoning over several visual perceptions. Most work trains end-to-end models that map an image and question directly to an answer~\citep{alayrac2022flamingo, BLIP2, liu2023visual, InstructBLIP, QwenVL}, and recent work improves their reasoning with test-time reasoning tokens~\citep{CoT, OpenAIo1} and reinforcement learning~\citep{DeepSeekR1, KimiK15}, which also teaches them to call visual tools~\citep{DeepEyes, PixelReasoner, OpenThinkIMG}. Perception and reasoning still share one forward pass, so their errors cannot be separated and nothing enforces logical reasoning, even when perception uncertainty is supplied as input~\citep{PSGP}. Compositional methods separate the two by making reasoning an explicit program over vision-model outputs.

\paragraph{Visual Programming.}
Visual programming~\citep{ViperGPT, Visprog, CodeVQA} has an LLM~\citep{brown2020language, Codex} write programs that coordinate pretrained vision and language models without training, so gains in those models carry over. VisProg~\citep{Visprog} composes predefined tools through a domain-specific language, ViperGPT~\citep{ViperGPT} writes Python over an exposed API, RVP~\citep{RVP} decomposes programs recursively, and others improve the prompting~\citep{PyramidCoder, ContextualCoder, AdaCoder}. A second line has an LLM coordinator choose each step from the text of previous tool outputs~\citep{IdealGPT, AVIS}, or trains one to do so, as in HYDRA~\citep{HYDRA} and MATA~\citep{MATA}. All resolve the query by executing the program, making a hard decision on each perception. ExoViP~\citep{ExoVIP} keeps the best-scoring candidate at each step, and TFAR~\citep{TFAR} calibrates tool outputs to select the regions an MLLM reasons over, but both use confidence to make a hard decision, not to reason over uncertain perceptions. EVPG~\citep{EVPG} keeps perceptions uncertain by executing the program as exact inference over a probabilistic graph, but requires fine-tuning its vision models on task labels and fixes its evidence collection strategy.\looseness=-1

\paragraph{Neuro-Symbolic Reasoning.}
Neuro-symbolic reasoning combines neural perception with formal symbolic inference~\citep{yu2023survey}. Neural module networks~\citep{andreas2016neural, hu2017learning, johnson2017inferring} and early neuro-symbolic VQA~\citep{yi2018neural, mao2019neuro} answer with question-specific module layouts or symbolic programs, and later variants execute probabilistic programs~\citep{vedantam2019probabilistic}, soft logic~\citep{aditya2018explicit, amizadeh2020neuro}, or LLM-written logic over learned grounding modules~\citep{LEFT, NeSyCoCo}, but all require task-specific training. Vieira~\citep{Vieira} embeds foundation models in the probabilistic language Scallop~\citep{Scallop}, but a hand-written per-dataset language fixes what evidence it collects, with the LLM used only to parse the query. NAVER~\citep{NAVER} generates ProbLog~\citep{Problog} rules for visual grounding, but its inferred probabilities only rank candidate boxes for a VLM to accept or reject. NePTune~\citep{NePTune} scores atomic predicates with a VLM and composes them with fuzzy operators rather than probabilistic inference, taking a VLM's text answer as fact wherever its program needs a decision. These methods keep perceptions uncertain, but each fixes its evidence collection strategy when it writes its program. {\tool} needs no per-dataset program, collects evidence guided only by the query and its history of actions without a hard decision on any perception, and answers by probabilistic logical reasoning over all the evidence.
\section{Method}
We present {\tool}, a training-free neuro-symbolic framework for compositional VQA that performs probabilistic logical reasoning over uncertain perception. Rather than making a hard decision on each perception, {\tool} retains the uncertainty of perceptions as probabilities and resolves it only at inference. Given one or more images and a natural-language query, {\tool} returns the most probable answer with its probability. As shown in \cref{fig:pipeline}, {\tool} operates in two stages: (1) an LLM coordinator adaptively collects the visual evidence (entities, attributes, and relationships) the query needs via tool calls to a VLM and detector, constructing a Bayesian network over the evidence (\cref{sec:bayesnet,sec:evidence}); (2) the evidence becomes ProbLog facts, a rule-generation LLM translates the query into a logic rule, and ProbLog performs exact inference over the network (\cref{sec:reasoning}).

\subsection{Bayesian Network over Visual Evidence}
\label{sec:bayesnet}
\begin{figure}[t]
  \centering
  \includegraphics[width=1\textwidth]{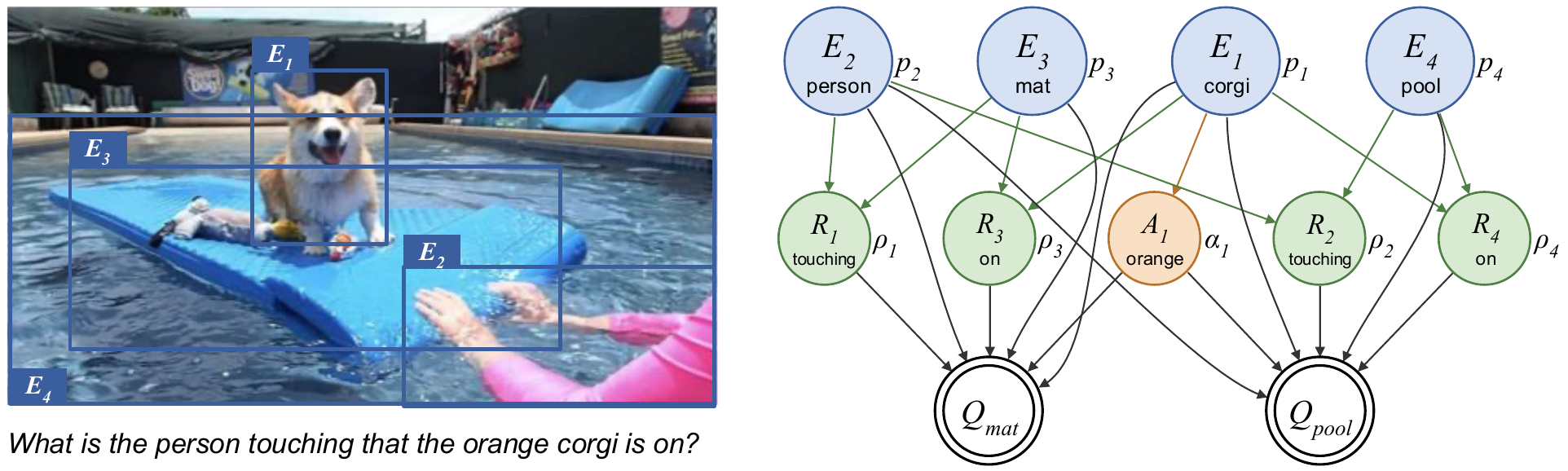}
    \caption{The three-layer Bayesian network for ``What is the person touching that the orange corgi is on?''. Entity nodes $E_i$ carry detection probabilities $p_i$, attribute and relationship nodes $A_j$ and $R_k$ carry conditional probabilities $\alpha_j$ and $\rho_k$ given their parent entities, and the hypothesis nodes $Q_{\text{mat}}$ and $Q_{\text{pool}}$ are deterministic functions of the nodes they reference, given by the query rule.}
  \label{fig:network}
\end{figure}
To perform probabilistic inference over uncertain perception, {\tool} models visual evidence and query logic as a three-layer Bayesian network depicted in \cref{fig:network}. A query defines a hypothesis space $\mathcal{H}$, the set of possible answers. The space is closed when the query determines it and open when the answer must be found in the image. The rule-generation LLM defines its members when it writes the rule (\cref{sec:reasoning}, \cref{app:hypotheses}). The network yields the probability that the query holds with each hypothesis $h\in\mathcal{H}$, and the most probable is selected as the final answer.

\paragraph{Entity layer.}
The first layer of the network consists of entity nodes $E_i \in \{0,1\}$, each indicating the presence of an object of a given class at a specified location, with probability:
\begin{equation}
P(E_i=1)=p_i.
\label{eq:entity}
\end{equation}
Each image also contributes a scene entity with probability $1$, which allows scene-level attributes (e.g., dark, indoors) and relations relative to the scene (e.g., in the foreground, near the center) to be represented like any other attribute or relationship (\cref{app:rules} gives example rules). Facts from every image of a question enter the same network.

\paragraph{Attribute and relationship layer.}
The second layer has attribute nodes $A_j \in \{0,1\}$, each with one parent entity $E_{\pi(j)}$, and relationship nodes $R_k \in \{0,1\}$, each with two parent entities $E_{\pi_1(k)}$ and $E_{\pi_2(k)}$. Each node is parameterized by its conditional probability given the presence of its entities:
\begin{align}
P\big(A_j=1 \mid E_{\pi(j)}=1\big)&=\alpha_j \label{eq:attr}\\
P\big(R_k=1 \mid E_{\pi_1(k)}=1,\,E_{\pi_2(k)}=1\big)&=\rho_k \label{eq:rel}
\end{align}
If any of its entities are missing, the node has zero probability, since an attribute or relationship cannot hold for a non-existent entity. An attribute therefore holds with probability $P(A_j=1)=p_{\pi(j)}\,\alpha_j$, the joint probability that its entity is present and has the attribute.

\paragraph{Logic layer.}
The third layer is composed of hypothesis nodes $Q_h \in \{0,1\}$, one per hypothesis $h\in\mathcal{H}$. Each is a deterministic logical function of the entity, attribute, and relationship nodes it references. It is equal to $1$ when they satisfy the query with hypothesis $h$ and $0$ otherwise, and adds no uncertainty of its own. This function is the query's logic rule, generated in \cref{sec:reasoning}.

\paragraph{Assumptions.}
Each perception is a separate observation with its own probability, and the network composes them under two assumptions. First, we assume that entities are mutually independent, so the presence of one entity does not change the probability of another (e.g., in \cref{fig:network}, knowing that the mat is present does not change the probability that the corgi is present). Second, we assume that attributes and relationships are conditionally independent given the entities. When their entities are present, the probability of one attribute or relationship does not depend on whether any other holds (e.g., knowing that the corgi is orange does not change the probability that it is on the mat). Formally, for the entity nodes $E$, attribute nodes $A$, and relationship nodes $R$, the assumptions are\looseness=-1
\begin{enumerate}[label=\textbf{A\arabic*}, itemsep=2pt, topsep=3pt, parsep=0pt]
\item $P(E)=\prod_i P(E_i)$
\item $P(A,R \mid E)=\prod_j P\big(A_j \mid E_{\pi(j)}\big)\,\prod_k P\big(R_k \mid E_{\pi_1(k)},\,E_{\pi_2(k)}\big)$
\end{enumerate}
Since perceptions may be correlated (e.g., multiple perceptions on the same image by the same model), we measure the extent to which these assumptions hold in practice in \cref{sec:independence}.

\paragraph{Inference.}
Inference computes $P(Q_h=1)$ for each hypothesis node. A scene $S=(E,A,R)$ is an assignment to the first two layers, and since $Q_h$ is a deterministic function of them, each scene determines the value of $Q_h$. Under A1 and A2, the probability of a scene factorizes as
\begin{equation}
P(S)=\prod_i P(E_i)\;\prod_j P\big(A_j \mid E_{\pi(j)}\big)\;\prod_k P\big(R_k \mid E_{\pi_1(k)},\,E_{\pi_2(k)}\big).
\label{eq:joint}
\end{equation}
Writing $\mathcal{S}_h$ for the scenes in which the query holds with hypothesis $h$,
\begin{equation}
P(Q_h=1)=\sum_{s\in\mathcal{S}_h} P(s).
\label{eq:marginal}
\end{equation}
Each hypothesis is inferred separately, so the probabilities do not need to sum to one over $\mathcal{H}$, and $P(Q_h=1)$ is the probability that the query holds with $h$. The answer is the most probable hypothesis,
\begin{equation}
h^\ast=\operatorname*{arg\,max}_{h\in\mathcal{H}} P(Q_h=1).
\label{eq:decision}
\end{equation}

\subsection{Adaptive Evidence Collection}

\label{sec:evidence}
\begin{figure}[t]
  \centering
  \includegraphics[width=1\textwidth, trim=0 15bp 0 3bp, clip]{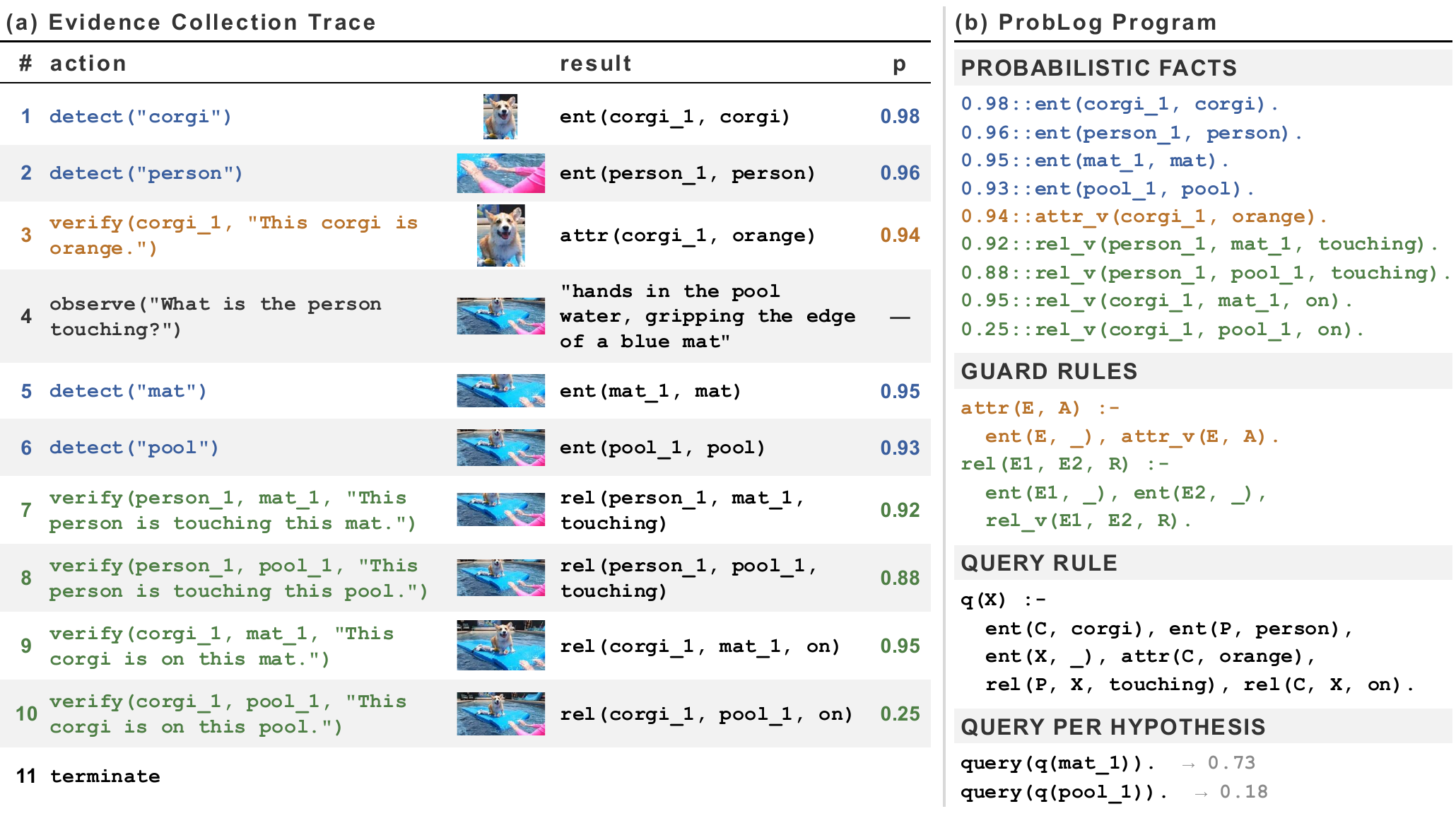}
    \caption{{\tool} on ``What is the person touching that the orange corgi is on?''. (a) The coordinator's actions, the crop each acts on, and its result with calibrated probability $p$. The observer's answer is context for the coordinator and does not become a fact. (b) The resulting ProbLog program: probabilistic facts, guard rules, the query rule with the hypothesis as its head argument, and one query per hypothesis, which ProbLog answers with $0.73$ for the mat and $0.18$ for the pool.}
  \label{fig:run}
\end{figure}
{\tool} constructs the network of \cref{sec:bayesnet} incrementally, using a coordinator to determine the visual evidence required to resolve the query. Each piece of evidence is obtained via an atomic call to a vision foundation model, isolating perception uncertainty from logical reasoning. The evidence collection stage loops until the network holds the evidence needed to resolve the query, as traced in \cref{fig:run}(a). The same LLM is the rule generator (\cref{sec:reasoning}). We evaluate several LLMs in both roles and several VLMs as the verifier and observer in \cref{sec:components}. \Cref{app:prompts} lists every prompt.

\paragraph{Coordinator.}
The coordinator is an LLM that reasons over the query and its own history of actions to decide which tool to call next. It collects evidence to resolve the query, and when it lacks the information to decide what evidence to collect, it asks the observer for visual context. Deciding an action requires the LLM to reason, so stronger reasoning capabilities yield better evidence (\cref{sec:components}). The network is initialized with only the scene entities, and the coordinator repeatedly chooses one of three actions, \texttt{detect}, \texttt{observe}, or \texttt{verify}, to build the rest of the network. The coordinator sees the result of every call: the entities a \texttt{detect} call finds, the fact that a \texttt{verify} call checked, or the answer an \texttt{observe} call returns, but never a probability. Detection and verification probabilities enter the network directly, withheld from the coordinator so that its reasoning is never conflated with perception uncertainty and it never makes a hard decision on a perception. This sequence of actions collects only the query-relevant components of the scene graph rather than an exhaustive description of the image, so the cost scales with the requirements of the question (\cref{app:cost}). The coordinator calls \texttt{terminate} once it judges sufficient evidence has been collected to resolve the query. A termination is refused while an entity the query names has not been detected, and a question that exhausts the action budget must be answered from the evidence collected so far (\cref{app:coordinator}).\looseness=-1

\paragraph{Detector.}
A \texttt{detect} call passes an image and an object class, written as free text, to an open-vocabulary object detector, requiring no set of predefined classes. The detector returns every instance as a bounding box with a score. The score reflects the detector's confidence that the box localizes an object of the class, and we calibrate it on a held-out set to approximate the probability of this event (\cref{sec:calibration}). Each instance becomes an entity node with calibrated score $p_i$ (\cref{eq:entity}). Proposals are pruned and overlapping boxes merged before they become entities (\cref{app:detector}).

\paragraph{Verifier.}
We use a VLM as the verifier for perception alone, passing only atomic statements so it is not asked to reason. A \texttt{verify} call takes an atomic true/false statement and a crop, and returns the probability that the statement is true. For an attribute, the statement references a single attribute and the crop is the entity's detection box; for a relationship, it references a single relationship between a pair of entities and the crop is the union of their two boxes. The statement may name any property the VLM can judge, whether concrete, like ``red'', or abstract, like ``looking sad''. Since the relevant entities must already have been detected to make the call, the statement and crop assume the entity is present (e.g., ``This corgi is orange'', ``This person is touching this mat''). To obtain the confidence, we read the VLM's token-level logits and take the maximum, $z_{\text{true}}$, over the tokens \{\texttt{True}, \texttt{true}, \texttt{TRUE}\}, and $z_{\text{false}}$ over \{\texttt{False}, \texttt{false}, \texttt{FALSE}\}.  The raw score is the sigmoid of their margin,
\begin{equation}
\sigma\big(z_{\text{true}}-z_{\text{false}}\big),
\label{eq:margin}
\end{equation}
and reflects the VLM's confidence in the statement. We calibrate it to approximate the conditional probabilities $\alpha_j$ and $\rho_k$ of \cref{eq:attr,eq:rel} (\cref{sec:calibration}).

\paragraph{Observer.}
We use a VLM as the observer. An \texttt{observe} call takes an image or crop and a question and returns a free-form answer. The coordinator itself never sees the image, so it is the observer's responsibility to supply visual context to the coordinator. The answer is never treated as evidence so it contributes nothing to the network. The coordinator instead uses it to disambiguate the query and to form candidate answers that it then verifies. For example, ``Is the woman watching the boy with binoculars?'' can be interpreted two ways, and asking the observer ``Who is holding the binoculars?'' resolves which interpretation to verify. In \cref{fig:run}(a), for ``What is the person touching that the orange corgi is on?'' the coordinator asks the observer what the person is touching, extracts the candidates---a mat and a pool---from its description, and then detects and verifies each.

\subsection{Probabilistic Logical Reasoning}
\label{sec:reasoning}
The second stage computes the probability of each hypothesis from the collected evidence and selects the most probable. It does so exactly with ProbLog~\citep{Problog}, a probabilistic logic programming language whose semantics match the network of \cref{sec:bayesnet}: its probabilistic facts are independent and carry the probabilities of \cref{eq:entity,eq:attr,eq:rel}, and its rules are deterministic and define the attribute, relationship, and hypothesis nodes. Each hypothesis node $Q_h$ of \cref{sec:bayesnet} is the head of a rule over the collected facts, and the success probability ProbLog computes for that head is $P(Q_h=1)$ of \cref{eq:marginal}. We utilize the code generation capability of the LLM to write the rule as a few lines of logic, as in \cref{fig:run}(b).

\paragraph{Converting visual evidence to probabilistic facts.}
Each entity node becomes a probabilistic fact. Each attribute or relationship node becomes a guard rule that holds only when its entities are present, with an auxiliary probabilistic fact carrying its conditional probability:
\begin{center}
\begin{tabular}{l}
\texttt{$p_i$::ent($e_i$, $c_i$).}\quad \texttt{$\alpha_j$::attr\_v($e$, $a$).}\quad \texttt{$\rho_k$::rel\_v($e_1$, $e_2$, $r$).} \\
\texttt{attr(E, A) :- ent(E, \_), attr\_v(E, A).} \\
\texttt{rel(E1, E2, R) :- ent(E1, \_), ent(E2, \_), rel\_v(E1, E2, R).}
\end{tabular}
\end{center}
ProbLog treats probabilistic facts as independent and rules as deterministic, and the query rule reaches \texttt{attr\_v} and \texttt{rel\_v} only via the guards, so the program's distribution is exactly \cref{eq:joint}.

\paragraph{Query rule generation.}
A rule-generation LLM translates the query into a ProbLog rule whose head is the hypothesis and whose body composes the collected facts through conjunction, disjunction, and negation, following the grammar in \cref{app:rules}. It may write and use helper rules of the same form. The hypothesis is the argument of the rule's head, and a separate query binds it to each $h\in\mathcal{H}$, so every hypothesis is scored by the same rule. The LLM takes $\mathcal{H}$ from the query for a closed set and from the candidates the coordinator collected for an open set. If a rule fails to compile or ground, the LLM regenerates it from the error message with a fixed number of attempts (\cref{app:rulegen}). A rule that compiles may still not represent the query correctly, and \cref{app:rule_errors} separates such errors from those of perception and evidence collection.

\paragraph{Inference and decision.}
ProbLog runs one query per hypothesis $h$ and computes $P(Q_h=1)$ by exact inference. {\tool} answers with the most probable hypothesis, $h^\ast$ in \cref{eq:decision}, and reports its probability $P(Q_{h^\ast}=1)$. In \cref{fig:run}(b), ProbLog returns $0.73$ for the mat and $0.18$ for the pool, and the mat is the correct answer. Exact inference remains tractable since query rules are short: $63\%$ of questions have a rule with one or two attribute or relationship atoms, $19\%$ with three to five, and only $18\%$ with six or more (\cref{tab:uncertainty_bins}). No query reached the ProbLog time limit (\cref{tab:failures}).
\section{Experiments}
\label{sec:experiments}
\label{sec:setup}

\paragraph{Benchmarks.}
We evaluate on five compositional VQA benchmarks that require multi-step reasoning over several perceptions without domain-specific knowledge: GQA, CLEVR, CLEVR-Humans, NLVR2, and COVR. The first three ask about a single image. GQA has open-ended questions about real images (balanced test-dev split). CLEVR and CLEVR-Humans both use synthetic scenes, the latter with human-written questions (validation split of each).\footnote{The test answers of CLEVR, CLEVR-Humans, and COVR are not released.\label{fn:testanswers}} The other two span several images. NLVR2 asks whether a sentence is true of a pair of real images (balanced subset of the test2 split), and COVR asks questions over a set of real images (validation split).\footref{fn:testanswers} From each split we sample $500$ questions (\cref{app:protocol}), and every method answers the same set. We report exact-match accuracy with $95\%$ bootstrap CIs, and compare {\tool} with DePROVE by a two-sided McNemar test.

\paragraph{Models.}
{\tool} uses its VLM only for observing visual context and verifying atomic statements, and leaves reasoning to the LLM (\cref{sec:evidence,sec:reasoning}). We therefore use a relatively small VLM, Qwen3.5-2B~\citep{qwen35} with thinking off, and a capable LLM, Qwen3-32B~\citep{qwen3} in thinking mode, with SAM3~\citep{sam3} as the detector (\cref{app:models}). In \cref{sec:components}, we further use two additional VLMs, the Flan-T5-XL variant of BLIP-2~\citep{BLIP2} and the Vicuna-13B variant of LLaVA v1~\citep{liu2023visual}. None of the three VLMs explicitly states that it was trained or tuned on GQA, CLEVR, CLEVR-Humans, NLVR2, or COVR. We use LLaVA v1 rather than LLaVA-1.5, since LLaVA-1.5's training data includes GQA. We also experiment with a weaker LLM, Qwen3-8B, with thinking on and off, which gives three levels of LLM reasoning.

\begin{table}[!ht]
\centering
\caption{Accuracy (\%) with $95\%$ CI on 500 questions per benchmark, with every method using Qwen3.5-2B, Qwen3-32B, and SAM3. A dash indicates an unsupported number of images.}
\label{tab:main}
\small
\setlength{\tabcolsep}{4pt}
\begin{tabular}{lccccc}
\toprule
Method & GQA & CLEVR & CLEVR-Humans & NLVR2 & COVR \\
\midrule
VisProg   & \res{48.6}{4.4} & \res{56.6}{4.4} & \res{56.2}{4.4} & \res{74.8}{3.7} & -- \\
ViperGPT  & \res{55.2}{4.4} & \res{61.8}{4.2} & \res{66.4}{4.1} & -- & -- \\
RVP       & \res{53.6}{4.4} & \res{70.2}{4.0} & \res{72.0}{3.9} & \res{75.8}{3.7} & \res{61.4}{4.2} \\
HYDRA     & \res{39.6}{4.3} & \res{48.6}{4.4} & \res{57.0}{4.4} & -- & -- \\
Vieira    & \res{48.8}{4.4} & \res{74.2}{3.8} & \res{57.8}{4.3} & -- & -- \\
NePTune   & \res{31.8}{4.0} & \res{74.8}{3.7} & \res{58.6}{4.3} & -- & -- \\
{\tool}   & \bres{62.2}{4.2} & \bres{96.0}{1.7} & \bres{81.6}{3.4} & \bres{81.4}{3.4} & \bres{70.0}{4.0} \\
\bottomrule
\end{tabular}
\end{table}
\paragraph{Baselines.}
We compare against six training-free compositional methods, VisProg~\citep{Visprog}, ViperGPT~\citep{ViperGPT}, RVP~\citep{RVP}, HYDRA~\citep{HYDRA}, Vieira~\citep{Vieira}, and NePTune~\citep{NePTune}. The compositional methods were originally published and scored using different detectors, LLMs, and VLMs. To ensure a fair comparison, we replace each method's original models with Qwen3.5-2B, Qwen3-32B, and SAM3, exactly the components {\tool} uses for its main results, and leave the rest of its pipeline unchanged. For HYDRA, we use its training-free variant, which runs without the RL agent. The scores of these models are calibrated the same way for every method (\cref{sec:calibration}). \Cref{app:baselines} lists both the original published results and the results we obtained from these compositional methods after the component change. We also compare {\tool} against directly using the VLMs to answer the questions, and \cref{app:e2e} gives the protocol we used for this comparison, along with results for Qwen3.5-2B with thinking on. Additionally, we compare {\tool} against DePROVE, a deterministic ablation of {\tool} that thresholds every perception, described in \cref{sec:uncertainty}.\looseness=-1

\subsection{Comparison with Training-Free Compositional Methods}
\label{sec:results}
{\tool} achieves the highest accuracy on all five benchmarks (\cref{tab:main}), improving over the best training-free compositional method by $21.2$ points on CLEVR (NePTune), $9.6$ on CLEVR-Humans (RVP), $8.6$ on COVR (RVP), $7.0$ on GQA (ViperGPT), and $5.6$ on NLVR2 (RVP). Only VisProg and RVP accept an image pair (NLVR2), and only RVP accepts the larger image sets of COVR, so the remaining methods are evaluated on GQA, CLEVR, and CLEVR-Humans alone. Since every method uses the same detector, VLM, and LLM, these gains stem from method design rather than the underlying components. The baselines cover both sides of the trade-off in \cref{sec:introduction}. VisProg, ViperGPT, RVP, and HYDRA make a hard decision on each perception. Like {\tool}, HYDRA collects evidence adaptively, choosing each step from the results of the previous ones. {\tool} outperforms HYDRA by $22.6$ points on GQA, $47.4$ on CLEVR, and $24.6$ on CLEVR-Humans (\cref{app:baselines}). Vieira and NePTune keep perceptions uncertain but fix what evidence to collect when their program is written. {\tool} outperforms Vieira and NePTune by at least $13.4$ points on GQA, $21.2$ on CLEVR, and $23.0$ on CLEVR-Humans. NePTune suffers most from its fixed evidence collection strategy, since its programs operate only on the entities its noun extractor reads off the question, which leaves most GQA questions without the object they ask about (\cref{app:baselines}).

\Needspace{14\baselineskip}
\subsection{Effect of Preserved Uncertainty}
\label{sec:uncertainty}

\begin{wraptable}{r}{0.55\textwidth}
\vspace{-\intextsep}
\centering
\caption{Accuracy (\%) of {\tool} and DePROVE on the same 500 questions per benchmark from the same evidence and rules. $\Delta$ is the percentage-point difference. $^{*}$~indicates $p<0.05$ (two-sided exact McNemar test).}
\label{tab:uncertainty}
\footnotesize
\setlength{\tabcolsep}{3pt}
\begin{tabular}{lccccc}
\toprule
Method & GQA & CLEVR & \shortstack{CLEVR-\\Humans} & NLVR2 & COVR \\
\midrule
DePROVE  & 55.4 & 93.4 & 78.8 & 81.6 & 63.2 \\
{\tool}  & 62.2 & 96.0 & 81.6 & 81.4 & 70.0 \\
$\Delta$ & +6.8$^{*}$ & +2.6$^{*}$ & +2.8$^{*}$ & $-$0.2 & +6.8$^{*}$ \\
\bottomrule
\end{tabular}
\vspace{-\intextsep}
\end{wraptable}
To isolate the effect of preserving perception uncertainty we construct DePROVE, a deterministic ablation that keeps {\tool}'s evidence and rule but rounds each calibrated detection and verification probability (\cref{sec:reliability}) to true or false at $0.5$, reducing the ProbLog program to boolean logic. Thresholding after calibration separates the effect of preserving probabilities from the effect of calibrating them. Since DePROVE has no concept of uncertainty, it equally prefers hypotheses that are all true, or all false, and must select one arbitrarily (\cref{app:protocol}), highlighting the penalty of disregarding perception uncertainty. {\tool} gains $6.8$ points on GQA, $2.6$ on CLEVR, $2.8$ on CLEVR-Humans, and $6.8$ on COVR from preserving uncertainty, each significant under McNemar (\cref{tab:uncertainty}).

\begin{table}[b]
\centering
\caption{Accuracy (\%) of {\tool} and DePROVE pooled over GQA, CLEVR, CLEVR-Humans, NLVR2, and COVR, by number of attribute and relationship atoms in the query rule and by evidence margin, the distance of the least certain fact the answer depends on from $0.5$. The $40$ questions whose rule has no such atom grounded in a collected fact are excluded.}
\label{tab:uncertainty_bins}
\small
\setlength{\tabcolsep}{4pt}
\begin{tabular}{lcccccccc}
\toprule
& \multicolumn{4}{c}{Number of atoms} & \multicolumn{4}{c}{Evidence margin, $\min|p-0.5|$} \\
\cmidrule(lr){2-5} \cmidrule(lr){6-9}
& 1 & 2 & 3--5 & 6+ & $<$0.1 & 0.1--0.2 & 0.2--0.3 & $\geq$0.3 \\
\midrule
Questions & 921 & 622 & 474 & 443 & 460 & 296 & 322 & 1{,}382 \\
DePROVE   & 69.9 & 69.6 & 77.2 & 90.3 & 63.7 & 59.5 & 65.5 & 84.2 \\
{\tool}   & 72.7 & 75.2 & 81.6 & 93.0 & 72.0 & 64.2 & 70.8 & 86.0 \\
$\Delta$  & +2.8 & +5.6 & +4.4 & +2.7 & +8.3 & +4.7 & +5.3 & +1.8 \\
\bottomrule
\end{tabular}
\end{table}
\Cref{tab:uncertainty_bins} breaks these gains down by perception uncertainty and by reasoning complexity. We measure perception uncertainty by the evidence margin, the distance of the least certain fact the answer depends on from the threshold, as the minimum identifies the single most borderline piece of evidence. We measure reasoning complexity by the number of attribute and relationship atoms in the query rule. {\tool} gains $8.3$ points on questions with an evidence margin below $0.1$, where at least one fact is close to the threshold, but only $1.8$ points when the margin is at least $0.3$, indicating the benefit of preserving uncertainty comes from the most borderline perceptions (\cref{app:qualitative} shows examples). The number of atoms shows no clear trend, since both methods evaluate the same rule over the same facts. A longer rule separates the two when the uncertainty of several facts compounds.

\subsection{Effect of Component Choice}
\label{sec:components}

To measure how {\tool} depends on its components, we perform two experiments, holding all other components constant and varying either the VLM or the LLM. Compared to asking the VLM to answer each question directly, {\tool} achieves an increase in accuracy of $11.2$--$34.6$ points using BLIP-2, $11.6$--$23.0$ using LLaVA, and $0.8$--$12.2$ using Qwen3.5-2B (\cref{tab:components}). BLIP-2 and LLaVA are least accurate when answering directly on CLEVR and CLEVR-Humans, where {\tool} achieves its largest increases, of $34.6$ points with BLIP-2 on CLEVR-Humans and $23.0$ with LLaVA on CLEVR. On the other hand, Qwen3.5-2B can answer $90.4\%$ of questions directly about the single image in each CLEVR problem, compared to only $57.8\%$ on the multi-image COVR benchmark, so {\tool}'s largest increase with Qwen3.5-2B, $12.2$ points, is on COVR. {\tool} relies on the VLM only for perception and reasons over the collected evidence, which suggests that these gains come from the neuro-symbolic reasoning. With thinking enabled, Qwen3.5-2B improves by up to $11.8$ points (\cref{tab:thinking}).\looseness=-1

\begin{table}[!ht]
\centering
\caption{Accuracy (\%) of {\tool} by VLM, with each VLM answering directly and serving as {\tool}'s verifier and observer, with Qwen3-32B and SAM3 fixed. $\Delta$ is the gain of {\tool}.}
\label{tab:components}
\small
\setlength{\tabcolsep}{4pt}
\begin{tabular}{llccccc}
\toprule
VLM & & GQA & CLEVR & CLEVR-Humans & NLVR2 & COVR \\
\midrule
\multirow{3}{*}{BLIP-2} & Direct & \res{38.4}{4.3} & \res{34.2}{4.1} & \res{30.4}{4.0} & \res{55.2}{4.4} & \res{42.4}{4.3} \\
& {\tool} & \bres{51.0}{4.4} & \bres{62.4}{4.2} & \bres{65.0}{4.2} & \bres{66.4}{4.1} & \bres{56.8}{4.4} \\
& $\Delta$ & +12.6 & +28.2 & +34.6 & +11.2 & +14.4 \\
\midrule
\multirow{3}{*}{LLaVA} & Direct & \res{35.6}{4.2} & \res{29.4}{4.0} & \res{24.8}{3.8} & \res{50.2}{4.4} & \res{39.8}{4.3} \\
& {\tool} & \bres{47.2}{4.4} & \bres{52.4}{4.4} & \bres{38.6}{4.3} & \bres{64.2}{4.3} & \bres{53.2}{4.4} \\
& $\Delta$ & +11.6 & +23.0 & +13.8 & +14.0 & +13.4 \\
\midrule
\multirow{3}{*}{Qwen3.5-2B} & Direct & \res{61.4}{4.2} & \res{90.4}{2.6} & \res{78.4}{3.6} & \res{77.8}{3.6} & \res{57.8}{4.3} \\
& {\tool} & \bres{62.2}{4.2} & \bres{96.0}{1.7} & \bres{81.6}{3.4} & \bres{81.4}{3.4} & \bres{70.0}{4.0} \\
& $\Delta$ & +0.8 & +5.6 & +3.2 & +3.6 & +12.2 \\
\bottomrule
\end{tabular}
\end{table}

Using a more capable LLM increases overall accuracy (\cref{tab:llm}). Allowing Qwen3-8B to think increases accuracy by $3.2$--$26.0$ points on the five benchmarks, and using the larger Qwen3-32B adds a further $3.4$--$11.4$ points. Since the LLM is responsible both for determining what information to query the VLM for (\cref{sec:evidence}), and for specifying how to combine it to reach an answer (\cref{sec:reasoning}), using a better LLM will improve both aspects, and hence increase accuracy. Results using the LLM to reason directly in natural language, instead of via ProbLog, are given in \cref{app:reasoning_baselines}.

\begin{table}[!ht]
\centering
\caption{Accuracy (\%) of {\tool} by LLM, with Qwen3.5-2B and SAM3 fixed.}
\label{tab:llm}
\small
\setlength{\tabcolsep}{4pt}
\begin{tabular}{lccccc}
\toprule
LLM & GQA & CLEVR & CLEVR-Humans & NLVR2 & COVR \\
\midrule
Qwen3-8B, thinking off & \res{49.4}{4.4} & \res{64.0}{4.2} & \res{65.0}{4.2} & \res{66.8}{4.1} & \res{46.2}{4.4} \\
Qwen3-8B, thinking on & \res{58.6}{4.3} & \res{90.0}{2.7} & \res{78.2}{3.7} & \res{70.0}{4.0} & \res{63.4}{4.2} \\
Qwen3-32B, thinking on & \bres{62.2}{4.2} & \bres{96.0}{1.7} & \bres{81.6}{3.4} & \bres{81.4}{3.4} & \bres{70.0}{4.0} \\
\bottomrule
\end{tabular}
\end{table}
\vspace{-\dimexpr\intextsep-\parskip\relax}

\subsection{Reliability of Probability Estimates}
\label{sec:reliability}

Inference consists of multiplying together the various $p_i$, $\alpha_j$, and $\rho_k$, as in \cref{eq:entity,eq:attr,eq:rel,eq:joint}. This is valid only if each is equal to the probability of the corresponding fact being true, and if assumptions A1 and A2 hold. We therefore assess how well calibrated the individual components are, rather than the pipeline's final answer, and test the validity of assumptions A1 and A2.

\paragraph{Calibration.}
\label{sec:calibration}
Both the box score for the detector and the logit margin for the verifier (\cref{eq:margin}) are converted to probabilities using Platt scaling~\citep{platt1999probabilistic}, that is, $P(\text{true}\mid s)=\sigma(as+b)$. The parameters $a$ and $b$ are found by maximum likelihood on a set of labeled true and false statements, separately for entities, attributes, and relationships. Since a map holds only for the distribution it is fitted on~\citep{saerens2002adjusting,alexandari2020maximum}, we fit two sets: for CLEVR and CLEVR-Humans we use held-out training scenes from CLEVR, and for GQA, NLVR2, and COVR we use COCO~\citep{lin2014microsoft}, VAW~\citep{pham2021learning}, and VSR~\citep{liu2023vsr} annotations of held-out Visual Genome photographs~\citep{krishna2017visual} (\cref{app:calsets,app:platt}). No image in either set appears in the evaluation questions. For the verifiers we further restrict the statements to be about entities that are present in the image, so that the resulting probabilities estimate the conditional probabilities $\alpha_j$ and $\rho_k$. We calculate the expected calibration error (ECE) using $10$ bins of equal mass~\citep{nixon2019measuring,roelofs2022mitigating}, over all boxes and statements output by the modules on images not used to fit the maps.\looseness=-1

\Needspace{11\baselineskip}
\begin{wraptable}[11]{r}{0.41\textwidth}
\vspace{-\intextsep}
\centering
\caption{Expected calibration error (\%, 10 equal-mass bins) of each fact type before and after calibration, on held-out facts.}
\label{tab:calibration}
\footnotesize
\setlength{\tabcolsep}{3pt}
\begin{tabular}{lcccc}
\toprule
& \multicolumn{2}{c}{Synthetic} & \multicolumn{2}{c}{Natural} \\
\cmidrule(lr){2-3} \cmidrule(lr){4-5}
Fact type & Raw & Cal. & Raw & Cal. \\
\midrule
Detector              & 15.15 & 0.67 & 2.47 & 2.65 \\
Attr. verifier        & 5.20  & 0.49 & 5.12 & 2.46 \\
Rel. verifier         & 25.67 & 0.68 & 2.65 & 1.14 \\
\bottomrule
\end{tabular}
\vspace{-\intextsep}
\end{wraptable}
\Cref{fig:reliability} and \cref{tab:calibration} show the reliability curves and ECEs before and after calibration. For the synthetic scenes none of the raw scores are well calibrated, with the detector tending to be under-confident, the attribute verifier mixed, and the relationship verifier over-confident throughout (maximum ECE $25.67$). After calibration all have ECE less than $1$. For the photographs all the raw scores are reasonably well calibrated (maximum ECE $5.12$). Calibration improves the two verifiers by about a factor of $2$ and leaves the detector essentially unchanged. All types of fact then have ECE less than $2.7$, so each parameter of the Bayesian network is a reasonable estimate of the probability that the corresponding fact is true.

\Needspace{12\baselineskip}
\begin{wraptable}{r}{0.57\textwidth}
\vspace{-\intextsep}
\centering
\caption{Pairwise independence check. $\Delta$ is the mean of $y_iy_j-p_ip_j$ over all pairs of held-out facts in the same image, in percentage points, zero under A1 and A2; gray is half the width of the 95\% bootstrap interval over images.}
\label{tab:independence}
\footnotesize
\setlength{\tabcolsep}{2.8pt}
\begin{tabular}{lcrcr}
\toprule
& \multicolumn{2}{c}{Synthetic} & \multicolumn{2}{c}{Natural} \\
\cmidrule(lr){2-3} \cmidrule(lr){4-5}
Assumption & $\Delta$ & Pairs & $\Delta$ & Pairs \\
\midrule
A1: entities      & \res{$-$0.30}{0.68} & 28{,}910  & \res{$-$0.49}{2.68} & 9{,}512 \\
A2: attributes    & \res{0.06}{0.13}  & 299{,}703 & \res{$-$1.18}{1.78} & 7{,}416 \\
A2: relationships & \res{$-$0.10}{0.30} & 404{,}630 & \res{$-$0.53}{3.12} & 1{,}102 \\
A2: attr.--rel. & \res{0.18}{0.18} & 606{,}992 & -- & -- \\
\bottomrule
\end{tabular}
\vspace{-0.7\intextsep}
\end{wraptable}
\paragraph{Independence.}
\label{sec:independence}
Assumptions A1 and A2 imply that two entities, two attributes, two relationships, or an attribute and a relationship in one image are independent events. Thus the probability of any two such events occurring together should equal the product of their individual probabilities, that is, one of $p_ip_j$, $\alpha_i\alpha_j$, $\rho_i\rho_j$, or $\alpha_i\rho_j$ (\cref{eq:joint}). We test this on the same held-out labeled facts as the ECEs (\cref{app:calsets}). Each fact has a true label $y\in\{0,1\}$ and a calibrated probability $p$. We consider all such pairs of facts occurring in the same image, and compute $\Delta$, the mean value of $y_iy_j-p_ip_j$. This should be zero if the facts are independent, and greater than zero if errors are positively correlated. Results are shown in \cref{tab:independence}. Pairs consisting of one attribute and one relationship fact are only considered for the synthetic set, as attribute and relationship labels come from different sets of photographs in the natural set (\cref{app:calsets}). In all cases $\Delta$ is less than $1.2$ points in magnitude, indicating that the products in \cref{eq:joint} are within about a point of the joint frequencies they stand for.

\section{Conclusion}
We presented {\tool}, a training-free neuro-symbolic framework that answers compositional VQA questions by adaptively gathering visual evidence without making a hard decision on any perception, and performing exact probabilistic inference in a Bayesian network of calibrated facts. Given matched components, {\tool} outperforms six other training-free compositional methods, and the non-thinking VLMs it is built on, across five benchmarks. Preserving perceptual uncertainty is most beneficial for questions whose answer depends on borderline judgments. The probabilities assigned to perceptual judgments are well calibrated, and the independence assumptions hold in practice. {\tool} delegates reasoning to an LLM and perception to a VLM, so it improves with advances in either. Future work could adapt {\tool} to other domains, with perceptual judgments from other foundation models (e.g., depth estimation for 3D scenes), and use richer symbolic representations beyond entities, attributes, and relationships.\looseness=-1

\subsection*{AI use statement}
We used generative AI tools to assist with writing and editing this paper, limited to copy-editing, tightening prose, and checking that the phrasing of claims matched the supporting results. We did not use generative AI tools for any of the other tasks for which ICLR requires disclosure. All AI-assisted text was reviewed and revised by the authors, and every claim it touches was checked against the corresponding table, figure, or experimental result. We take responsibility for the final content of this work.

\subsection*{Reproducibility statement}
We have taken various steps to ensure the reproducibility of our work. \Cref{sec:bayesnet,sec:evidence,sec:reasoning} specify the method, and \cref{app:prompts} lists every prompt. \Cref{app:models} gives the model checkpoints and decoding settings. \Cref{app:detector,app:coordinator,app:rulegen} give the hyperparameters, and \cref{app:calsets,app:platt} give the calibration sets and fitted parameters. \Cref{app:protocol} describes the question samples and scoring, and \cref{app:baselines,app:e2e} describe the baseline adaptations and the direct VLM protocol.

\bibliography{iclr2027_conference}
\bibliographystyle{iclr2027_conference}

\clearpage
\appendix
\raggedbottom

\section{Implementation Details}
\label{app:implementation}

\subsection{Detector Settings}
\label{app:detector}

SAM3 candidates with a score of at least $0.005$ are merged by non-maximum suppression at an IoU of $0.70$, and then cut relative to the best box for the query: a candidate is kept only if its score is at least \mbox{$\max(\tau,\,\alpha\cdot s_{\max})$}. The cut is relative because SAM3 scores are not comparable across class phrases. On natural images we set $\tau=0.04$ and $\alpha=0.80$, and retain up to $4$ boxes for each \texttt{detect} call. For the synthetic images we need to count every instance of an object, so we set $\tau=0.30$ and $\alpha=0.60$, retaining up to $16$ boxes. To verify an attribute, the verifier is shown a crop of the entity's box, enlarged on every side by $15\%$ of the box's width and height. To verify a relationship, it is shown the union of the two entities' boxes, enlarged in the same way.

\subsection{Models and Decoding}
\label{app:models}

Details of the detector and VLM checkpoints are given in \cref{tab:models}. For every method except HYDRA, we call the LLMs (Qwen3-32B and Qwen3-8B) with temperature $0$ and seed $0$, allowing up to $6{,}144$ tokens when thinking is on and $256$ otherwise. For HYDRA, since it relies on regenerating a failed program, we instead sample from the LLM at temperature $1.0$ (\cref{app:baselines}). Calls to the observer are decoded greedily and allow up to $160$ new tokens. Each ProbLog query has a $90$\,s time limit.

\begin{table}[ht]
\centering
\caption{Detector and VLM checkpoints on the Hugging Face Hub.}
\label{tab:models}
\small
\begin{tabular}{lll}
\toprule
Model & Checkpoint & Revision \\
\midrule
SAM3 & \texttt{facebook/sam3} & \texttt{3c879f3} \\
Qwen3.5-2B & \texttt{Qwen/Qwen3.5-2B} & \texttt{15852e8} \\
BLIP-2 Flan-T5-XL & \texttt{Salesforce/blip2-flan-t5-xl} & \texttt{0eb0d3b} \\
LLaVA v1 (Vicuna-13B) & \begin{tabular}[t]{@{}l@{}}\texttt{liuhaotian/llava-v1-0719-336px-}\\\texttt{lora-merge-vicuna-13b-v1.3}\end{tabular} & \texttt{cf9e42a} \\
\bottomrule
\end{tabular}
\end{table}

\subsection{Coordinator}
\label{app:coordinator}

The coordinator has a budget of $32$ actions per question. In the final $2$ actions, only \texttt{terminate} is allowed. If the action budget is exhausted and no \texttt{terminate} action has been taken, the question is answered based on the evidence gathered to that point. A \texttt{terminate} action is refused if any entity referred to in the query has not been detected, and the coordinator is prompted to continue. This may happen up to $5$ times for any one question. Questions for which no valid rule is produced, no candidate answer is found, ProbLog times out, or a runtime error occurs are all counted as incorrect. The number of such questions for each benchmark is shown in \cref{tab:failures}.

\begin{table}[ht]
\centering
\caption{Questions without an answer, out of $500$ per benchmark. Each is counted as incorrect.}
\label{tab:failures}
\small
\begin{tabular}{lccccc}
\toprule
 & GQA & CLEVR & CLEVR-Humans & NLVR2 & COVR \\
\midrule
No valid rule after the last attempt & 0 & 0 & 6 & 3 & 0 \\
No candidate answer & 7 & 0 & 0 & 0 & 5 \\
ProbLog timeout & 0 & 0 & 0 & 0 & 0 \\
Runtime error & 0 & 0 & 0 & 0 & 0 \\
\midrule
Total & 7 & 0 & 6 & 3 & 5 \\
\bottomrule
\end{tabular}
\end{table}

\subsection{Hypothesis Spaces}
\label{app:hypotheses}

The way the hypothesis space $\mathcal{H}$ of \cref{sec:bayesnet} is constructed varies with question type, as shown in \cref{tab:hypotheses}. To answer open questions the coordinator asks the observer the original question, or some sub-question, and extracts candidate answers, verifying each in turn. There is no limit on the number of candidates. The rule-generation LLM writes one query for each member of $\mathcal{H}$ (see \cref{sec:reasoning}).

\begin{table}[ht]
\centering
\caption{Construction of the hypothesis space by question type.}
\label{tab:hypotheses}
\small
\begin{tabular}{lp{0.30\linewidth}p{0.36\linewidth}}
\toprule
Question type & $\mathcal{H}$ & Source of members \\
\midrule
Binary (yes/no, true/false) & $\{\texttt{true},\texttt{false}\}$ & Fixed by the query \\
Counting & $\{0,\dots,n\}$ & The $n$ detected entities of the counted class \\
Closed-set & \raggedright The options listed in the query, or the possible values of the queried attribute & Fixed by the query \\
Open-set & Verified candidates & Extracted by the coordinator\newline from the observer's answers \\
\bottomrule
\end{tabular}
\end{table}

\subsection{Rule Generation}
\label{app:rulegen}

A generated rule must have the expected head, parse under the grammar shown in \cref{fig:grammar}, and be successfully grounded and compiled by ProbLog. If not, the LLM is prompted to regenerate the rule, together with the error message, for at most $3$ attempts. A question whose rule still fails after the last attempt is counted as incorrect and included in the counts in \cref{tab:failures}.

\subsection{Evaluation Protocol}
\label{app:protocol}

We sample $500$ questions from each benchmark (\cref{tab:samples}). Question types are those of \cref{tab:hypotheses}. The NLVR2 statements are $250$ true and $250$ false, and each COVR question spans two to five images. On CLEVR and CLEVR-Humans, the closed-set questions are attribute queries (e.g., ``What size is the sphere?''), whose options are the possible values of the queried attribute.

\begin{table}[ht]
\centering
\caption{The $500$ sampled questions of each benchmark, by question type.}
\label{tab:samples}
\small
\begin{tabular}{llccccc}
\toprule
Benchmark & Split & Images & Binary & Closed-set & Open-set & Counting \\
\midrule
GQA & balanced test-dev & 270 & 207 & 54 & 239 & -- \\
CLEVR & validation & 492 & 203 & 179 & -- & 118 \\
CLEVR-Humans & validation & 500 & 149 & 197 & -- & 154 \\
NLVR2 & balanced test2 & 500 pairs & 500 & -- & -- & -- \\
COVR & validation & 1{,}547 & 274 & 99 & 58 & 69 \\
\bottomrule
\end{tabular}
\end{table}

Answers are converted to lower case and trimmed of leading and trailing white space before exact match. Articles are not removed. Counts are compared as digits, true and false as \texttt{True} and \texttt{False}. $95\%$ confidence intervals are calculated as percentile intervals from $10{,}000$ bootstrap resamples of the $500$ questions. Ties arising from the rounding of probabilities in DePROVE are broken randomly.

\section{Example Query Rules}
\label{app:rules}
\lstdefinestyle{rule}{basicstyle=\ttfamily\small,columns=fullflexible,keepspaces=true,breaklines=true,breakatwhitespace=true,breakindent=2em,xleftmargin=1.5em,aboveskip=3pt,belowskip=3pt,showstringspaces=false}
\begin{figure}[ht]
\centering
$
\def\arraystretch{1.1}
\setlength{\arraycolsep}{2pt}
\begin{array}{lll}
\texttt{q}(X) & \texttt{:-} & \mathcal{G}\texttt{.} \\
\mathcal{G} & ::= & \mathcal{L}
\mid (\mathcal{G}\ \texttt{,}\ \mathcal{G})
\mid (\mathcal{G}\ \texttt{;}\ \mathcal{G}) \\
\mathcal{L} & ::= & \mathcal{A}
\mid \texttt{\textbackslash+}\ (\mathcal{G}) \\
\mathcal{A} & ::= & \texttt{ent}(E, C)
\mid \texttt{attr}(E, A)
\mid \texttt{rel}(E_1, E_2, R)
\end{array}
$
\caption{Grammar of the query rule. The head \texttt{q}$(X)$ takes the hypothesis $X$, bound to each $h\in\mathcal{H}$ at query time. A goal $\mathcal{G}$ composes literals by conjunction and disjunction, a literal $\mathcal{L}$ is an atom or a negated goal, and an atom $\mathcal{A}$ is a collected fact. Counts and helper rules are extensions shown in the examples below.}
\label{fig:grammar}
\end{figure}
For each question we show the hypothesis space $\mathcal{H}$ and the rule which the rule-generation LLM writes over the facts described in \cref{sec:reasoning}, using the grammar in \cref{fig:grammar} and the prompt in \cref{app:prompts}. We do not list the actual facts; a complete program, with its facts and rule, is shown in \cref{fig:run}(b), and further examples of collected facts in \cref{app:qualitative}. Entities are represented by variables, each of which ranges over the detected entities of the named class. Each image is also represented by an entity of its own, the scene entity, which is named after the image and has probability one. Every entity \texttt{E} detected in image \texttt{S} is linked to it by \texttt{rel(E, S, in)}, which holds whenever \texttt{E} is present, so a rule can state which image an entity is in. We allow two extensions of the grammar: \texttt{count\_eq(N, E, G)}, true if there are exactly \texttt{N} distinct bindings of \texttt{E} such that \texttt{G} is true, which is expanded to plain ProbLog before inference; and integer comparisons of the resulting counts. All hypotheses are scored using a single rule, with one \texttt{query(q(h))} for each $h\in\mathcal{H}$. For binary questions, the rule for false is the negation of the rule for true, so the two probabilities add up to one. We write out the rule for false only in the Existential example.

\paragraph{Existential.}
``Is there a red car on the road?'' with $\mathcal{H}=\{\texttt{true},\texttt{false}\}$.
\begin{lstlisting}[style=rule]
q(true) :- ent(C, car), attr(C, red), ent(R, road), rel(C, R, on).
q(false) :- \+ (ent(C, car), attr(C, red), ent(R, road),
    rel(C, R, on)).
\end{lstlisting}
Variables \texttt{C} and \texttt{R} range over all detected cars and roads, so the rule is a disjunction over every pairing.

\paragraph{Negation.}
``Is there a car that is not red?''
\begin{lstlisting}[style=rule]
q(true) :- ent(C, car), \+ attr(C, red).
\end{lstlisting}
The \texttt{ent} atom is needed to test for existence of the entity in question, since if it is not present, any attribute it may have is assigned probability zero, and hence \texttt{\textbackslash+ attr(C, red)} alone would be true of a non-existent car.

\paragraph{Universal.}
``Are all the cars red?''
\begin{lstlisting}[style=rule]
q(true) :- \+ (ent(C, car), \+ attr(C, red)).
\end{lstlisting}
A statement about all members of a set holds exactly when no member is a counterexample. If no cars are detected at all, this is vacuously true. Depending on the wording of the question, a rule can add \texttt{ent(\_, car)} to test for the existence of at least one car.

\paragraph{Disjunction.}
``Is there either a cat or a dog?''
\begin{lstlisting}[style=rule]
q(true) :- (ent(C, cat) ; ent(D, dog)).
\end{lstlisting}
Since both disjuncts may be true simultaneously, the probability is that at least one is true, not the sum of the two.

\paragraph{Options in the query.}
``Is the cat on the sofa or on the bed?'' with $\mathcal{H}=\{\texttt{sofa},\texttt{bed}\}$, the options listed in the question.
\begin{lstlisting}[style=rule]
q(X) :- ent(C, cat), ent(O, X), rel(C, O, on).
query(q(sofa)).
query(q(bed)).
\end{lstlisting}
The hypothesis \texttt{X} is bound to a class, so only one rule is required, and each option is tested against it. The hypotheses are inferred separately, so it may be that neither holds, for example if the cat is on the floor. The answer is the more probable of the two.

\paragraph{Scene-level attribute.}
``Is it dark outside?''
\begin{lstlisting}[style=rule]
q(true) :- ent(img, scene), attr(img, dark).
\end{lstlisting}
Since \texttt{img} is the scene entity, with probability one, the hypothesis probability is simply the probability that the verifier assigns to the statement.

\paragraph{Position in the image.}
``On which side of the picture is the car?'' with $\mathcal{H}=\{\texttt{left},\texttt{right}\}$.
\begin{lstlisting}[style=rule]
q(X) :- ent(C, car), ent(img, scene), rel(C, img, X).
query(q(left)).
query(q(right)).
\end{lstlisting}
A relation between an entity and the scene entity is verified on the image as a whole (see \cref{app:prompts}), so the location of the entity in the picture is a relationship fact like any other.

\paragraph{Open set over entities.}
``What is the man holding?'' with $\mathcal{H}$ the candidates the coordinator extracted from the observer's answer and verified, e.g.\ $\{\texttt{umbrella},\texttt{bag}\}$.
\begin{lstlisting}[style=rule]
q(X) :- ent(M, man), ent(O, X), rel(M, O, holding).
query(q(umbrella)).
query(q(bag)).
\end{lstlisting}
If the detector finds no entity corresponding to a particular candidate, there is no corresponding \texttt{ent} fact, and hence the hypothesis has probability zero.

\paragraph{Open set over attribute values.}
``What color is the cube left of the sphere?'' with $\mathcal{H}$ the colors proposed by the observer, e.g.\ $\{\texttt{red},\texttt{blue}\}$.
\begin{lstlisting}[style=rule]
q(X) :- ent(C, cube), ent(S, sphere), rel(C, S, left_of), attr(C, X).
query(q(red)).
query(q(blue)).
\end{lstlisting}
The hypotheses are not mutually exclusive, since the network does not prevent the same cube from being both red and blue. We take as answer the hypothesis with the highest probability, which is the probability that the query holds for that color.

\paragraph{Shared variable.}
``Does the sphere have the same color as the cube?''
\begin{lstlisting}[style=rule]
q(true) :- ent(S, sphere), ent(Q, cube), attr(S, X), attr(Q, X).
\end{lstlisting}
\texttt{X} ranges over all colors verified for both the sphere and the cube, so there is one disjunct for each such color, the conjunction of the two verifications.

\paragraph{Helper rule.}
``Is there a red cube to the left of another red cube?''
\begin{lstlisting}[style=rule]
red_cube(E) :- ent(E, cube), attr(E, red).
q(true) :- red_cube(A), red_cube(B), rel(A, B, left_of).
\end{lstlisting}
The helper is a deterministic rule, identical in form to the query rule, so introduces no additional uncertainty. \texttt{A} and \texttt{B} are necessarily different entities, since there are no relationship facts relating an entity to itself.

\paragraph{Counting.}
``How many red cars are there?'' with $\mathcal{H}=\{0,\dots,n\}$ for the $n$ detected cars.
\begin{lstlisting}[style=rule]
q(N) :- count_eq(N, C, (ent(C, car), attr(C, red))).
query(q(0)). ... query(q(n)).
\end{lstlisting}
The count is of distinct bindings of \texttt{C}, so if there are multiple facts involving a particular entity, it is only counted once. The various hypotheses are mutually exclusive and cover all possibilities.

\paragraph{Count comparison.}
``Are there more cars than trucks?''
\begin{lstlisting}[style=rule]
q(true) :- count_eq(N1, C, ent(C, car)),
    count_eq(N2, T, ent(T, truck)), N1 > N2.
\end{lstlisting}
Each \texttt{count\_eq} can bind its count to any value, so there is one disjunct for every pair of counts satisfying the comparison.

\paragraph{Multiple images.}
``There is a dog in the left image but not in the right image.'' over an image pair, with the images named \texttt{left} and \texttt{right}.
\begin{lstlisting}[style=rule]
q(true) :- ent(D, dog), rel(D, left, in),
    \+ (ent(E, dog), rel(E, right, in)).
\end{lstlisting}
Facts from both images enter a single network, but each entity is only related to its own image by an \texttt{in} fact.

\paragraph{Quantifying over images.}
``Is there a dog in every image?'' over a set of images.
\begin{lstlisting}[style=rule]
q(true) :- \+ (ent(S, scene), \+ (ent(D, dog), rel(D, S, in))).
\end{lstlisting}
The scene variable \texttt{S} ranges over all images of the question. Rules for statements quantified over images are therefore similar to those quantified over entities.

\section{Prompts}
\label{app:prompts}

We list the prompt templates for each LLM and VLM role in {\tool}. The same prompts are used on every benchmark and for every question type; only the images, the query, and the collected evidence vary. Placeholders are in braces.

\paragraph{Coordinator.}
The coordinator prompt defines the three actions and \texttt{terminate} (\cref{sec:evidence}).
\begin{promptbox}{Coordinator prompt}
You collect visual evidence for a query about one or more images that you cannot see. A logic rule later answers the query from the evidence you collect, so you never answer it yourself.

The images are named {images}. Each image starts as a scene entity with the same name, which stands for the whole image.

On each turn, reply with exactly one action:

detect <image> | <class>
    Ask the detector for every instance of one object class in one image. The class is one plain noun ("dog", "cube", "person"). You get back entity ids and where each one is: "e2 (left, lower, 12% of image)". Each entity is one detected object, and the object the query means may be any of them.

observe <entity> | <question>
    Ask the observer a question about an entity (its crop) or about a whole image (its scene entity). You get back a free-form answer. Use it to understand the query and to find the candidate answers; it is never evidence itself.

verify <entity> | <attribute> | <statement>
verify <entity>+<entity> | <relation> | <statement>
    Ask the verifier whether one atomic statement is true: one attribute of one entity ("orange", "wooden", "sitting", "dark"), or one relation between two entities, subject first ("on", "holding", "left_of"). Name the attribute or relation in lowercase words joined by underscores, and write the statement as one plain sentence about "this" object, assuming it is there: "This corgi is orange.", "This person is touching this mat." An attribute of a whole image is verified on its scene entity ("This scene is dark."), and so is a relation to the image ("This lamp is on the left side of this image." as e3+img | left).
    You only learn that the call was made; the probability goes to the evidence. Verify every candidate answer, not only the one you expect, so the rule can compare them.

terminate
    Finish once you judge that the evidence the query needs has been collected, including a verification of every candidate answer you found. terminate is refused while an entity the query names has not been detected.

Reply with exactly one action and nothing else.
\end{promptbox}
On each turn, the coordinator receives this prompt followed by the query and its own history of actions, and nothing else. It chooses exactly one action per turn, so the history has one line per action taken so far, in order. Each line records the call and its result: the entities a \texttt{detect} call finds, the fact that a \texttt{verify} call was made, or the answer an \texttt{observe} call returns, but never a probability. For the query of \cref{fig:run}, on the fifth turn, after four actions, the coordinator receives the prompt followed by

\begin{promptbox}{Coordinator input on the fifth turn of the query in Figure~\ref{fig:run}}
Images: img. Query: What is the person touching that the orange corgi
    is on?
detect img | corgi -> e1 (center, lower, 20% of image)
detect img | person -> e2 (right, middle, 30% of image)
verify e1 | orange | This corgi is orange. -> done
observe e2 | What is the person touching? -> "hands in the pool water,
    gripping the edge of a blue mat"

28 actions left. Your next action:
\end{promptbox}

Each line of the history takes exactly one of the following forms, depending on the action taken on that turn; the last form appears when a termination is refused.

\begin{promptbox}{History line formats}
detect {image} | {class}
    -> e1 ({horizontal}, {vertical}, {area}% of image), e2 (...)
       (or: nothing found)
observe {entity} | {question}
    -> "{free-form answer}"
verify {entity} | {attribute} | {statement}
    -> done
verify {entity}+{entity} | {relation} | {statement}
    -> done
terminate refused: {entity the query names} has not been detected
\end{promptbox}

\paragraph{Rule generation.}
The rule-generation prompt gives the fact predicates of \cref{sec:reasoning}, the grammar of \cref{fig:grammar} with the count extension of \cref{app:rules}, and the queries for each hypothesis space of \cref{tab:hypotheses}. \texttt{\{facts\}} lists the collected facts without probabilities, and \texttt{\{candidates\}} lists the candidates of an open query (``CANDIDATES: mat, pool'') and is empty otherwise.
\begin{promptbox}{Rule-generation prompt}
You write the logic rule that answers a query from the evidence collected about one or more images. ProbLog evaluates the rule over the evidence, and the answer is the hypothesis whose query is most probable. You never see the images and you never write probabilities.

The evidence is listed under FACTS, without probabilities:
  ent(E, C)       entity E is an object of class C; each image is also
                  a scene entity of class scene, named after the image
  attr(E, A)      entity E has attribute A
  rel(E1, E2, R)  entity E1 stands in relation R to entity E2;
                  rel(E, S, in) holds for every entity E detected
                  in image S

The rule:
  The head is q(X), where X is the hypothesis. The body combines atoms
    with "," (and), ";" (or, inside parentheses), and "\+ ( ... )"
    (not). Every entity the body refers to needs its ent atom:
    \+ attr(E, red) alone is also true of an entity that is not there.
  You may define helper rules of the same form.
  count_eq(N, E, G) holds when exactly N distinct bindings of E
    satisfy the goal G, and counts may be compared as integers
    (>, <, >=, =<, =:=).
  Use classes, attributes, and relations exactly as they are written
    under FACTS. Use variables for entities, except the scene
    entities, which you may name.

Then write one query per hypothesis, query(q(h)).:
  a true/false query    q(true) :- G.  q(false) :- \+ (G).
                        query(q(true)). query(q(false)).

  options in the query  one query per option

  an open query         one query per candidate listed
                        under CANDIDATES

  a "how many" query    q(N) :- count_eq(N, E, G).
                        query(q(0)). ... query(q(n)).
                        with n the number of detected entities
                        of the counted class

FACTS:
{facts}
QUERY: {query}
{candidates}
\end{promptbox}
A rule that fails the head check, the grammar check, or ProbLog grounding and compilation is returned with the error:

\begin{promptbox}{Rule-repair message}
Your previous rule was:
{rule}
It was rejected: {error}
Write the corrected rule and its queries, and nothing else.
\end{promptbox}

\paragraph{Verifier.}
The verifier receives the statement of a \texttt{verify} call and the crop of its entity, or the union of the two boxes for a relationship (\cref{sec:evidence}), and we read the logits of the first answer token (\cref{eq:margin}).

\begin{promptbox}{Verifier prompt}
Determine if the following statement about this image is true or false.

Statement: "{s}"

Answer with ONLY "True" or "False".
\end{promptbox}

\paragraph{Observer.}
The observer receives the question of an \texttt{observe} call and the crop of its entity, or the whole image for a scene entity.

\begin{promptbox}{Observer prompt}
Answer the question about this image in one or two sentences. Say what the answer most likely is and, if you are not sure, what else it could be. Describe only what you can see.

Question: {question}
\end{promptbox}

The prompt used for direct VLM answering is given in \cref{app:e2e}. Baseline methods use their original prompts (\cref{app:baselines}).

\section{Direct VLM Answering Protocol}
\label{app:e2e}

The VLMs in \cref{tab:components} all receive the image(s) and question as input and answer directly, and their responses are evaluated using the same exact-match protocol as the other methods (see \cref{app:protocol}).

\paragraph{Prompt.}
The questions are presented verbatim, with a single instruction specifying the desired response format and no examples. For Qwen3.5-2B and LLaVA v1 this is ``Answer with a single word or short phrase.'', and for the statements ``Statement: ``$\langle s\rangle$'' Considering both images together, is this statement TRUE or FALSE? Respond with exactly one word: True or False.'' BLIP-2 is given its native format, ``Question: $\langle q\rangle$ Short answer:'' and ``Question: Is the following statement true or false? ``$\langle s\rangle$'' Short answer:''. All models decode greedily without thinking. Since answers are a word or short phrase, generation is capped at $32$ new tokens. Images are supplied at their original size, except that any image whose longer side exceeds $1{,}024$ pixels is scaled down to that length.

\paragraph{Multiple images.}
Qwen3.5-2B accepts several images as input, so for NLVR2 the two images are supplied as ``LEFT image:'' and ``RIGHT image:'', and for COVR as ``Image 1:'', ``Image 2:'', \dots, with an appropriate instruction as to the number of images. Since BLIP-2 and LLaVA v1 accept only one image, for NLVR2 the two images are placed side by side at a common height with a $16$ pixel gap between them, and for COVR up to $3$ images per row are each fitted into a $512$ pixel square cell, with remaining images on subsequent rows, and an instruction that the image consists of $2$, or $k$, separate photographs. No image is answered separately.

\paragraph{Answer extraction.}
The entire decoded sequence is taken as the model's response. This is case-folded, with consecutive whitespace characters replaced by a single space, and leading and trailing punctuation and quotation marks removed. Words representing numbers between $0$ and $20$ are converted to the corresponding digit. For statements and yes/no questions, the response is taken as the first occurrence of one of \{\texttt{true}, \texttt{false}, \texttt{yes}, \texttt{no}\}, or incorrect if none of these occurs. A zero-length response is also counted as incorrect.

\paragraph{Thinking.}
We also evaluate Qwen3.5-2B with thinking enabled, using the same prompts and scoring (\cref{tab:thinking}). The limit is $32{,}768$ tokens, as recommended by the Qwen3.5-2B model card~\citep{qwen35card}. If the model is still thinking close to the limit, we close the thinking block so that it gives its answer within the limit, as Qwen3's creators do when its thinking budget is reached~\citep{qwen3}. This happens on $14$ GQA, $8$ CLEVR, $16$ CLEVR-Humans, $1$ NLVR2, and $15$ COVR questions. A question that still has no answer at the limit is counted as incorrect, as it is for {\tool} (\cref{tab:failures}). With thinking enabled, Qwen3.5-2B alone is on par with {\tool} on GQA, CLEVR-Humans, and COVR and ahead on NLVR2 (\cref{tab:thinking}). {\tool} remains ahead on CLEVR, and by $5.2$ points on questions whose rule has six or more atoms (the top bin of \cref{tab:uncertainty_bins}).

\begin{table}[ht]
\centering
\caption{Accuracy (\%) of Qwen3.5-2B answering directly with thinking off and on, and of {\tool}, which uses Qwen3.5-2B with thinking off, on $500$ questions per benchmark.}
\label{tab:thinking}
\small
\setlength{\tabcolsep}{4pt}
\begin{tabular}{lccccc}
\toprule
Method & GQA & CLEVR & CLEVR-Humans & NLVR2 & COVR \\
\midrule
Qwen3.5-2B, thinking off & \res{61.4}{4.2} & \res{90.4}{2.6} & \res{78.4}{3.6} & \res{77.8}{3.6} & \res{57.8}{4.3} \\
Qwen3.5-2B, thinking on & \res{60.0}{4.3} & \res{92.0}{2.4} & \res{84.0}{3.3} & \res{88.2}{2.9} & \res{69.6}{4.0} \\
{\tool} & \res{62.2}{4.2} & \res{96.0}{1.7} & \res{81.6}{3.4} & \res{81.4}{3.4} & \res{70.0}{4.0} \\
\bottomrule
\end{tabular}
\end{table}

\section{Baselines Under Matched Components}
\label{app:baselines}

Since each of the compositional baselines has its own LLM, VLM, and detector, and was evaluated using a different set of questions, the accuracies reported in the respective papers cannot be compared directly with ours. In \cref{tab:baselines} we show for each method both the accuracy reported in the paper, and the accuracy obtained using the matched components described in \cref{sec:setup}, on our sets of questions. Only the matched-component figures allow fair comparison between methods, and the difference between the two sets of figures conflates effects due to different components and different question sets. We describe below what components we kept unchanged from each method, and which we replaced.

\begin{table}[ht]
\centering
\caption{Published accuracy (\%) of each baseline with its original components, and accuracy under the matched components of \cref{tab:main}. A dash marks a benchmark the method did not report or does not accept. Published numbers come from each paper's own evaluation set, not our $500$-question samples: VisProg reports GQA on up to $20$ test-dev questions per question type and NLVR2 on the full public test set, both with majority voting over five prompts; ViperGPT and RVP report GQA test-dev; HYDRA reports GQA without stating the split, and its number is from the variant without the RL agent; RVP reports COVR on the test set; Vieira reports Recall@1 on $500$ GQA and $480$ CLEVR questions; and NePTune reports CLEVR on its first $2{,}000$ questions and CLEVR-Humans without stating the question set, both with InternVL2.5-8B and DeepSeek-V3.1. {\tool} has no separate published numbers; its matched-component row is that of \cref{tab:main}.}
\label{tab:baselines}
\small
\setlength{\tabcolsep}{3pt}
\begin{tabular}{lcccccccccc}
\toprule
& \multicolumn{5}{c}{Published} & \multicolumn{5}{c}{Matched components} \\
\cmidrule(lr){2-6} \cmidrule(lr){7-11}
Method & GQA & CLEVR & \shortstack{CLEVR-\\Humans} & NLVR2 & COVR & GQA & CLEVR & \shortstack{CLEVR-\\Humans} & NLVR2 & COVR \\
\midrule
VisProg  & 50.5 & --   & -- & 62.4 & --   & 48.6 & 56.6 & 56.2 & 74.8 & -- \\
ViperGPT & 48.1 & --   & -- & --   & --   & 55.2 & 61.8 & 66.4 & --   & -- \\
RVP      & 45.6 & --   & -- & --   & 52.7 & 53.6 & 70.2 & 72.0 & 75.8 & 61.4 \\
HYDRA & 46.9 & -- & -- & -- & -- & 39.6 & 48.6 & 57.0 & -- & -- \\
Vieira   & 57.9 & 46.3 & -- & --   & --   & 48.8 & 74.2 & 57.8 & --   & -- \\
NePTune  & --   & 92.7 & 87.7 & --   & --   & 31.8 & 74.8 & 58.6 & --   & -- \\
\midrule
{\tool}  & --   & --   & -- & --   & --   & \textbf{62.2} & \textbf{96.0} & \textbf{81.6} & \textbf{81.4} & \textbf{70.0} \\
\bottomrule
\end{tabular}
\end{table}

\paragraph{VisProg.}
Given a set of in-context examples, VisProg~\citep{Visprog} uses GPT-3 to generate a program expressed in a special-purpose language, and evaluates this using a fixed set of modules, including, for GQA, ViLT to answer VQA questions and OWL-ViT to locate objects. For GQA we use the supplied prompt (consisting of 20 examples), the interpreter, and the crop, count and eval modules, replacing GPT-3 with Qwen3-32B, the VQA module with Qwen3.5-2B returning up to $32$ tokens, and OWL-ViT with SAM3 to locate objects. The NLVR2 prompt supplied with VisProg, which we use verbatim, causes generation of a program referring to the two images \texttt{LEFT} and \texttt{RIGHT}, consisting of a sequence of calls to the VQA module on each image, combined by \texttt{EVAL}, yielding the truth value of the statement. None of the answers or bounding boxes returned by any of the modules are accompanied by a score, so no calibration is applicable.

\paragraph{ViperGPT.}
ViperGPT~\citep{ViperGPT} uses Codex to generate Python code to answer the question, making use of various functions provided by an \texttt{ImagePatch} API. These in turn call various models: GLIP for detection, BLIP-2 for \texttt{simple\_query}, X-VLM for \texttt{verify\_property}, MiDaS for depth, and GPT-3 for \texttt{llm\_query}. We use all the \texttt{ImagePatch} functions as supplied, together with the GQA prompt, the code that executes the generated program, and the fall-back of using the VQA model if the program fails. We replace Codex with Qwen3-32B, GLIP with SAM3 (with appropriate conversion of bounding box format and crop margin), BLIP-2 with Qwen3.5-2B, and the X-VLM similarity calculation in the \texttt{verify\_property} function with a true/false score from Qwen3.5-2B, calibrated as in {\tool} (\cref{sec:calibration}). MiDaS is left unchanged, but is never called under the released settings for GQA.

\paragraph{RVP.}
RVP~\citep{RVP} extends ViperGPT with recursion, allowing the program to make further calls to the LLM (GPT-3.5-turbo) to answer sub-questions, and otherwise uses the same functions as ViperGPT. We use the supplied recursive prompt, executor and \texttt{ImagePatch}, and make the same replacements of models as for ViperGPT, including returning a calibrated true/false score from the \texttt{verify\_property} function. RVP accepts a list of images as input. For NLVR2 we supply the $2$ images, and for COVR the $2$--$5$ images associated with each question, in the order given in the dataset, using the prompt supplied with RVP for COVR. It is left to the generated program to determine how to make use of the various images.

\paragraph{HYDRA.}
HYDRA~\citep{HYDRA} iteratively plans candidate instructions to answer the question, each with a confidence score, selects one to execute, generates Python code to carry it out against a ViperGPT-style \texttt{ImagePatch} API, and uses the result to update a summary of progress so far, which is input to planning the next instruction. The planner and code generator are LLMs; the controller that selects the instruction is the only trained component, learned by RL. We therefore use the released version of HYDRA without this controller, which simply selects the highest-scoring instruction from the planner, and which the HYDRA paper reports as achieving $46.9\%$ on GQA compared with $47.9\%$ with the controller. With this exception we use the GQA prompts, the executor, and the limits on instruction samples, steps and retries as supplied, making the same replacements of models as for ViperGPT, and using Qwen3-32B in place of ChatGPT. If a list of instructions or a program fails, HYDRA will re-generate it, which, with greedy decoding, would produce identical output. We therefore allow Qwen3-32B to sample, using the default settings (temperature and top $p$ both $1.0$). Using greedy decoding, HYDRA achieves $32.0\%$ on GQA and $32.6\%$ on CLEVR. As for ViperGPT and RVP, we use the GQA prompt also for CLEVR and CLEVR-Humans. Since HYDRA accepts only one image as input, we do not run it on NLVR2 or COVR.

\paragraph{Vieira.}
Vieira~\citep{Vieira} uses GPT-4 to translate the question into a query referring to various predicates, which is evaluated using Scallop, the predicates being grounded using OWL-ViT and CLIP for CLEVR, and OWL-ViT and ViLT for GQA, with spatial relations determined from geometric relationships between bounding boxes. We leave unchanged the query language, the method of evaluation by Scallop returning up to $k$ ($=3$) most likely proofs, and calculation of geometric predicates, using Qwen3-32B to generate the query, SAM3 for object detection, and Qwen3.5-2B to score each possible value for each property, normalizing these scores over the set of possible values. No code to evaluate questions from GQA was supplied with Vieira, but the paper states that it is an adaptation of that used by VisProg. We therefore attempt to implement this adaptation from the GQA modules supplied with VisProg, using the same 20 examples as prompt, again returning no scores. For CLEVR (and CLEVR-Humans) we use the supplied code, calibrating the property scores as in {\tool} (\cref{sec:calibration}).

\paragraph{NePTune.}
NePTune~\citep{NePTune} generates Python code, using DeepSeek-V3.1, making use of a range of `soft' operations on tensors, which are grounded using Grounding DINO for detection, InternVL2.5-8B for scoring, and SAM 2 plus Depth Anything V2 for spatial functions. We leave unchanged all prompts, definitions of these operations, the spatial functions with their SAM 2 and depth assets, methods to extract nouns from the question, and the number ($3$) of execution attempts. We replace DeepSeek-V3.1 with Qwen3-32B, Grounding DINO with SAM3, and InternVL2.5-8B with Qwen3.5-2B, returning a yes/no score calibrated as in {\tool} (\cref{sec:calibration}). For CLEVR-Humans we use the appropriate prompt supplied with NePTune. NePTune's accuracy on GQA is low because it will only generate code referring to objects corresponding to nouns extracted from the question. This works well for the restricted set of objects occurring in CLEVR questions, but means that for most GQA questions the object asked about is not available.

\section{Calibration Details}
\label{app:calibration}

\subsection{Calibration Sets}
\label{app:calsets}

\Cref{tab:calsets} gives details of the various held-out sets described in \cref{sec:calibration}. All maps are fitted to the distribution of inputs expected when the relevant module is deployed~\citep{guo2017calibration,kuppers2020multivariate}. The detector map is fitted to the distribution of proposals output by SAM3, labeled according to whether they correspond to an annotated object. We do not fit to annotated boxes, as the distribution of scores over detected and annotated boxes will be different~\citep{xu2017scene,zellers2018neural}. The verifier maps are fitted to distributions of input statements of the type that will be presented to the verifier at inference time, since scores output by a VLM will depend on the exact phrasing of the statement~\citep{zhao2021calibrate}. All these statements relate to objects known to be present in the image, so the maps should approximate the conditional probabilities in \cref{eq:attr,eq:rel}. There is no attempt to balance the numbers of true and false statements, as this would alter the prior probability of each class.

\paragraph{Synthetic set.}
All objects, their attributes and pairwise relationships are fully annotated for the rendered images, so all labels can be taken as exact. We use $120$ images from the CLEVR training set to construct this held-out set. To obtain labels for fitting the detector map, SAM3 is run on each image for the generic class \texttt{object} and for each of the three shapes (\texttt{cube}, \texttt{sphere}, \texttt{cylinder}), and each proposal classified as positive or negative depending on whether it correctly localizes an object of the appropriate class~\citep{kuppers2020multivariate}. To fit the attribute verifier map, each matched object is tested with all possible values for all attributes (for example, ``The object is red.''), the correct value giving a positive label, the rest negative. To fit the relationship verifier map, all ordered pairs of matched objects are tested with the statement that the first is larger than the second (``The object outlined in red is larger than the object outlined in blue.''), the label being determined from their annotated sizes. These maps are then evaluated against the facts collected for the $500$ CLEVR evaluation questions ($4{,}981$ detector proposals, $14{,}819$ attribute statements and $15{,}244$ relationship statements), whose scenes are similarly fully annotated.

\paragraph{Natural-image set.}
There is no guarantee that all objects and their attributes and relationships are annotated for any given photograph, and in particular this is not true of the scene graphs provided with GQA~\citep{chen2019scene,wang2020tackling}. Hence absence of an annotation does not imply a negative label. So photographs are drawn from various subsets of Visual Genome~\citep{krishna2017visual}, none overlapping with those used in the evaluation questions, all with some form of explicit negative annotation. Photographs also annotated in COCO are used to fit the detector map, as COCO provides exhaustive annotations for $80$ object classes~\citep{lin2014microsoft}. As above, SAM3 is run for classes occurring, and classes not occurring, in each image, and proposals labeled in the same way. VG photographs in VAW~\citep{pham2021learning}, where each object is annotated with a list of attributes known to be present and a list known to be absent, are used to fit the attribute verifier map, testing each object/attribute combination as a statement (``The shirt is red.''). VG photographs in VSR~\citep{liu2023vsr}, for which various statements about pairs of objects, with human-validated truth values, are provided (``The cat is behind the laptop.''), are used to fit the relationship verifier map. The two objects are localized using SAM3, and the statement presented to the verifier with the union of the two resulting boxes. As none of these types of annotation are available for the photographs used at evaluation time, ten-fold cross-fitting is performed, that is, each map is fitted on $90\%$ of the images and evaluated on the remaining $10\%$.

\begin{table}[ht]
\centering
\caption{Held-out calibration sets. A fact is a detector proposal or a verifier statement; a positive is a proposal that localizes an annotated object or a statement labeled true.}
\label{tab:calsets}
\small
\begin{tabular}{llrrr}
\toprule
Fact type & Source & Images & Facts & Positives \\
\midrule
\multicolumn{5}{l}{\textit{Synthetic}} \\
Detector & CLEVR training scenes & 120 & 1{,}469 & 1{,}453 \\
Attribute verifier & CLEVR training scenes & 120 & 10{,}995 & 2{,}932 \\
Relationship verifier & CLEVR training scenes & 120 & 4{,}376 & 1{,}043 \\
\midrule
\multicolumn{5}{l}{\textit{Natural}} \\
Detector & COCO annotations of VG photographs & 499 & 2{,}640 & 2{,}159 \\
Attribute verifier & VAW annotations of VG photographs & 439 & 2{,}078 & 1{,}098 \\
Relationship verifier & VSR statements on VG photographs & 1{,}136 & 1{,}766 & 921 \\
\bottomrule
\end{tabular}
\end{table}

\subsection{Fitted Maps}
\label{app:platt}

\Cref{tab:platt} lists the fitted parameters of $P(\text{true}\mid s)=\sigma(as+b)$, where $s$ is the logit of the SAM3 score for a detection and the margin $z_{\text{true}}-z_{\text{false}}$ of \cref{eq:margin} for a statement, so $a=1$, $b=0$ is the uncalibrated map. On the natural set the parameters are the mean over the ten folds; their standard deviation across folds is at most $0.03$.

\begin{table}[ht]
\centering
\caption{Fitted Platt parameters with Qwen3.5-2B as the verifier.}
\label{tab:platt}
\small
\begin{tabular}{lrrrr}
\toprule
& \multicolumn{2}{c}{Synthetic} & \multicolumn{2}{c}{Natural} \\
\cmidrule(lr){2-3} \cmidrule(lr){4-5}
Map & $a$ & $b$ & $a$ & $b$ \\
\midrule
Detector              & $2.18$ & $2.37$  & $0.98$ & $0.06$ \\
Attribute verifier    & $0.93$ & $-0.98$ & $0.71$ & $0.07$ \\
Relationship verifier & $1.45$ & $-5.22$ & $1.00$ & $0.18$ \\
\bottomrule
\end{tabular}
\end{table}

\begin{figure}[ht]
\centering
\vspace{-0.36em}
\includegraphics[width=0.9\linewidth]{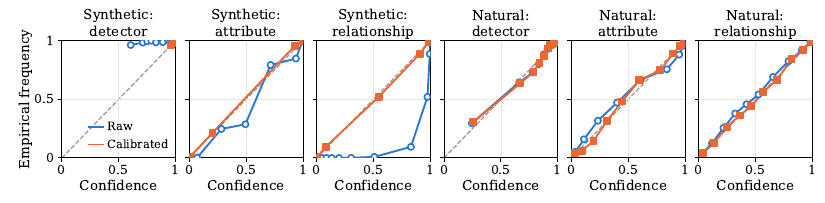}
\vspace{-0.1em}
\caption{Reliability diagrams of each fact type before and after calibration, on held-out labeled facts, with 10 equal-mass bins.}
\label{fig:reliability}
\end{figure}

\section{Qualitative Examples}
\label{app:qualitative}

\begin{figure}[ht]
\centering
\includegraphics[width=\linewidth]{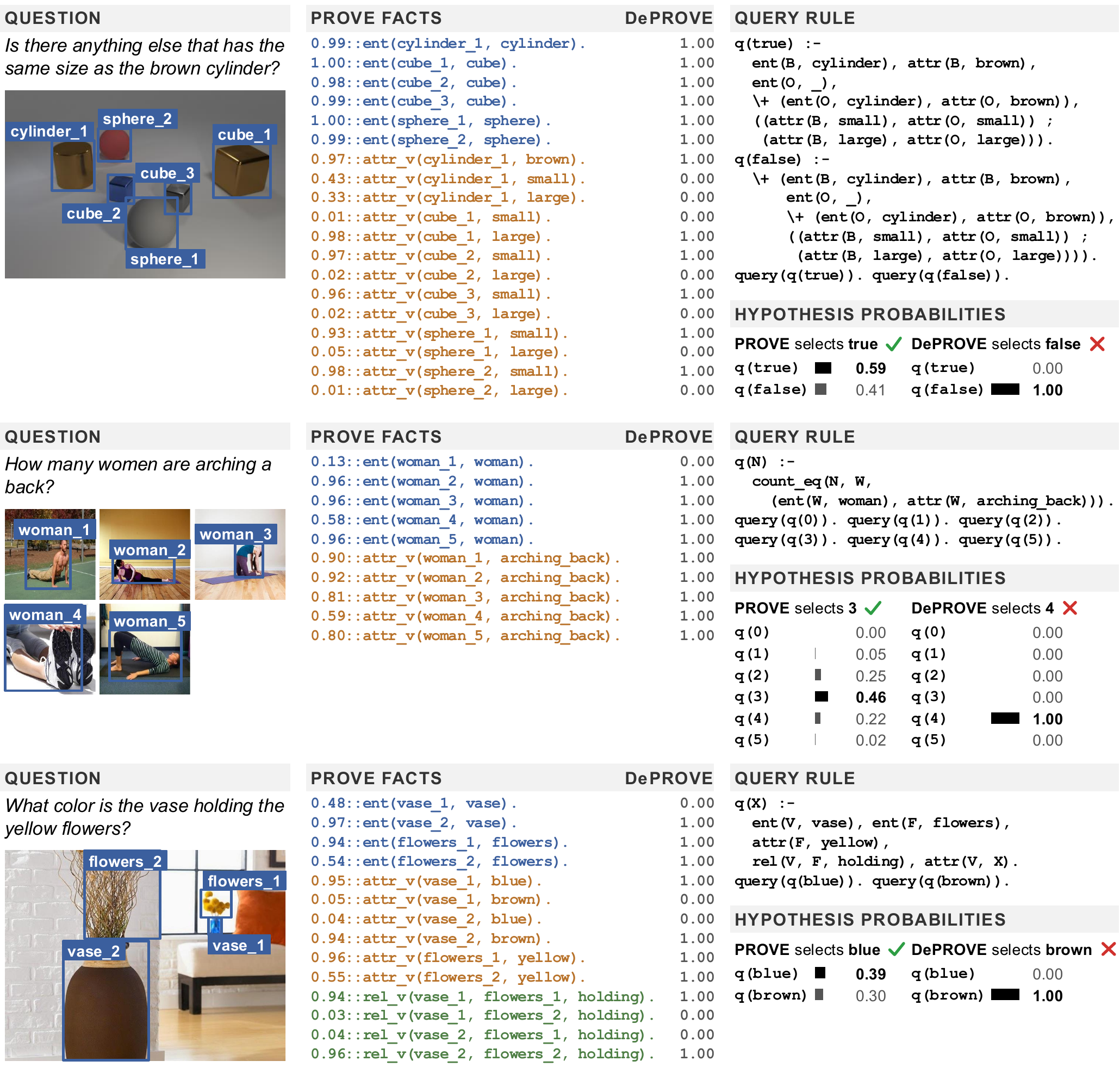}
\caption{Illustrative examples where {\tool} and DePROVE select different answers. The DePROVE column gives each fact after rounding, and the guard rules of \Cref{fig:run} apply. Preserving uncertainty is especially beneficial in these examples considering the borderline facts of \texttt{cylinder\_1} (top), \texttt{woman\_4} (middle), and \texttt{vase\_1} and \texttt{flowers\_2} (bottom).}
\label{fig:qualitative}
\end{figure}

\Cref{fig:qualitative} shows three examples where preserving perception uncertainty changes the answer. In each example {\tool} and DePROVE share the same evidence and rule, and differ only in whether the detection and verification probabilities are kept or rounded to true or false. In each, the least certain fact is close to the threshold, where {\tool} gains the most over DePROVE (\Cref{tab:uncertainty_bins}).

\section{Sources of Error}
\label{app:rule_errors}

Since {\tool} is evaluated end to end, the results reported in \cref{sec:results} reflect the combined effect of errors made at all three stages: perception, evidence collection, and rule generation. The number of rules that fail to compile is shown in \cref{tab:failures}, but a rule may compile successfully yet fail to correctly capture the query. We can disentangle these error sources by providing increasing amounts of ground-truth information to the system, as shown in \cref{tab:rule_errors}. If we use only those facts gathered by the coordinator, but replace their values with the corresponding ground truth, we eliminate any error due to imperfect perception. Providing all available ground-truth facts about the scene to the LLM for rule generation further eliminates errors due to failure to gather sufficient evidence, leaving only errors in rule generation. We evaluate on the $500$ questions used in \cref{sec:results} for CLEVR, with their scene annotations, and on $500$ questions drawn from the validation split for GQA (as the test-dev split is released without scene graphs), using the provided scene graphs as source of ground truth.

\begin{table}[ht]
\centering
\caption{Accuracy (\%) of {\tool} with its own perception, with the facts it collected set to their true values (no perception errors), and with every ground-truth fact of the scene given to the rule-generation LLM (no perception or evidence collection errors), on $500$ questions per benchmark. GQA uses the validation split, which is released with scene graphs.}
\label{tab:rule_errors}
\small
\begin{tabular}{lcc}
\toprule
Facts given to {\tool} & CLEVR & GQA \\
\midrule
Its own perception & \res{96.0}{1.7} & \res{67.6}{4.1} \\
Collected facts, set to their true values & \res{97.2}{1.5} & \res{87.8}{2.9} \\
Every ground-truth fact of the scene & \res{100.0}{0.0} & \res{91.2}{2.5} \\
\bottomrule
\end{tabular}
\end{table}

For CLEVR, providing perfect perception increases overall accuracy to $97.2\%$ (from $96.0\%$), and providing all ground-truth facts increases it to $100\%$. Thus errors in perception account for $1.2$ points, in evidence collection $2.8$, and in rule generation none. For GQA, the corresponding figures are $87.8\%$ and $91.2\%$ (from $67.6\%$), so errors in perception account for $20.2$ points, in evidence collection $3.4$, and in rule generation $8.8$.

\section{Reasoning Baselines}
\label{app:reasoning_baselines}

We compare {\tool} with two baselines in which Qwen3-32B reasons in natural language, with thinking on and the settings of \cref{app:models} (\cref{tab:reasoning_baselines}). In the first, the LLM queries the VLM directly. It asks Qwen3.5-2B questions about the image under the same action budget as {\tool}, without any other tool, and then answers the query itself. In the second, the LLM reasons over the facts {\tool} collected, in place of ProbLog. It receives the query and these facts and answers the query, once with each fact rounded to true or false as in DePROVE and once with each fact's calibrated probability. Every method answers the same $500$ questions per benchmark.

\begin{table}[ht]
\centering
\caption{Accuracy (\%) of {\tool} and of baselines in which Qwen3-32B reasons in natural language, either by querying the VLM directly or over the facts {\tool} collected, given as true or false or with their probabilities. DePROVE and {\tool} reason with ProbLog over the same facts, on $500$ questions per benchmark.}
\label{tab:reasoning_baselines}
\small
\setlength{\tabcolsep}{3pt}
\begin{tabular}{lccccc}
\toprule
Method & GQA & CLEVR & \shortstack{CLEVR-\\Humans} & NLVR2 & COVR \\
\midrule
LLM querying the VLM & \res{54.6}{4.4} & \res{72.2}{3.9} & \res{75.2}{3.7} & \res{81.4}{3.4} & \res{53.0}{4.4} \\
LLM over collected facts (true or false) & \res{55.2}{4.4} & \res{91.0}{2.5} & \res{79.0}{3.5} & \res{80.8}{3.5} & \res{63.0}{4.2} \\
LLM over collected facts (probabilities) & \res{58.0}{4.4} & \res{90.8}{2.5} & \res{81.4}{3.4} & \res{80.8}{3.5} & \res{64.0}{4.2} \\
DePROVE & \res{55.4}{4.4} & \res{93.4}{2.1} & \res{78.8}{3.6} & \res{81.6}{3.4} & \res{63.2}{4.2} \\
{\tool} & \res{62.2}{4.2} & \res{96.0}{1.7} & \res{81.6}{3.4} & \res{81.4}{3.4} & \res{70.0}{4.0} \\
\bottomrule
\end{tabular}
\end{table}

The LLM querying the VLM is behind {\tool} by $7.6$ points on GQA, $23.8$ on CLEVR, $6.4$ on CLEVR-Humans, and $17.0$ on COVR, which highlights the benefit of {\tool}'s evidence collection and logical reasoning. The LLM over the collected facts is behind {\tool} by $7.0$ points on GQA, $5.0$ on CLEVR, and $7.0$ on COVR without probabilities. With probabilities it is behind by $4.2$, $5.2$, and $6.0$ points, and here only the reasoner differs, which suggests that symbolic inference helps on these benchmarks. On CLEVR-Humans the LLM over the collected facts is behind by $2.6$ points without probabilities and $0.2$ with them, both within the $95\%$ confidence interval of the paired difference. All three baselines are within $0.6$ points of {\tool} on NLVR2.

\section{Computational Cost}
\label{app:cost}
\Cref{tab:cost} reports the median cost of {\tool} per question on a sample of $100$ questions per benchmark. The time is measured by running one question at a time on one H100 GPU. As described in \cref{sec:evidence}, {\tool} obtains each perception via an individual call, so that the associated uncertainty is isolated. There will therefore be a minimum of one \texttt{detect} call per class of object involved in the query for each image, and one \texttt{verify} call per attribute or relationship to be determined. {\tool} does not collect evidence about an image exhaustively, so the cost scales with what the question requires. Questions in GQA relate to only one image and typically depend on few facts, so few calls are required. Questions in CLEVR typically involve determination of a chain of attributes and relationships (such as size, color and position), requiring more \texttt{verify} calls; however, as they specify exactly what is to be checked, fewer calls to the observer are required. Questions in CLEVR-Humans are human-written and generally involve shorter chains than those in CLEVR, so require fewer \texttt{verify} calls, but use the observer for context. Statements in NLVR2 are also human-written and span two images, so require more \texttt{verify} calls than questions in GQA, and also use the observer for context. COVR questions span up to five images, so they need the most calls.

\Cref{tab:latency} gives the distribution of this time, together with the time of Qwen3.5-2B alone with thinking enabled, measured in the same way on the same questions through its final answer (a limit of $32{,}768$ tokens, with an answer forced at the limit). At the median, the VLM alone is faster than {\tool} on every benchmark. At the 95th percentile, it takes longer than {\tool} on GQA and CLEVR.

\begin{table}[ht]
\centering
\caption{Median cost of {\tool} per question on a sample of $100$ questions per benchmark, as calls to each tool, input and output tokens of the LLM (Qwen3-32B) with thinking included in the output, and seconds measured one question at a time on an H100 GPU.}
\label{tab:cost}
\small
\begin{tabular}{lcccccc}
\toprule
 & \multicolumn{3}{c}{Tool calls} & \multicolumn{2}{c}{LLM tokens} & \\
\cmidrule(lr){2-4} \cmidrule(lr){5-6}
Benchmark & Detect & Verify & Observe & Input & Output & Seconds \\
\midrule
GQA & 1.5 & 1 & 2 & 12,464 & 2,920 & 35.8 \\
CLEVR & 2 & 5.5 & 0 & 15,644 & 10,241 & 124.6 \\
CLEVR-Humans & 1 & 2 & 1 & 7,346 & 4,922 & 60.5 \\
NLVR2 & 2 & 3 & 3 & 23,541 & 7,235 & 88.8 \\
COVR & 12.5 & 9 & 7 & 102,023 & 26,555 & 325.3 \\
\bottomrule
\end{tabular}
\end{table}

\begin{table}[ht]
\centering
\caption{Seconds per question for {\tool} and for Qwen3.5-2B answering directly with thinking enabled, on the same $100$ questions per benchmark as \cref{tab:cost}.}
\label{tab:latency}
\small
\begin{tabular}{llccc}
\toprule
Benchmark & Method & Median & 95th percentile & Maximum \\
\midrule
GQA & {\tool} & 35.8 & 99.4 & 167.9 \\
 & Qwen3.5-2B, thinking on & 8.6 & 374.0 & 653.0 \\
\midrule
CLEVR & {\tool} & 124.6 & 302.6 & 511.0 \\
 & Qwen3.5-2B, thinking on & 11.7 & 435.1 & 616.7 \\
\midrule
CLEVR-Humans & {\tool} & 60.5 & 166.2 & 319.1 \\
 & Qwen3.5-2B, thinking on & 7.8 & 111.3 & 190.7 \\
\midrule
NLVR2 & {\tool} & 88.8 & 216.5 & 381.8 \\
 & Qwen3.5-2B, thinking on & 8.3 & 91.7 & 200.3 \\
\midrule
COVR & {\tool} & 325.3 & 1,852.2 & 2,216.7 \\
 & Qwen3.5-2B, thinking on & 15.1 & 703.2 & 715.7 \\
\bottomrule
\end{tabular}
\end{table}

\end{document}